\documentclass[10pt,a4paper,logo]{paper}

\usepackage[all]{hypcap}

\usepackage[authoryear, round, sort]{natbib}

\usepackage{nicefrac}       
\usepackage{multirow}
\usepackage[capitalize]{cleveref}
\usepackage{dsfont}
\usepackage{makecell}
\usepackage{subcaption}
\usepackage{bbm}
\usepackage{wrapfig}
\usepackage{mathtools,xparse}
\usepackage{array}
\usepackage{scalerel}
\usepackage{tablefootnote}
\usepackage{tocloft}
\usepackage{adjustbox}
\usepackage{setspace}
\usepackage[most,skins,theorems]{tcolorbox}

\newtcolorbox{promptbox}{
  colback=gray!5,
  colframe=gray!70,
  boxrule=0.8pt,
  arc=2mm,
  left=10pt,
  right=10pt,
  top=10pt,
  bottom=10pt,
  width=\linewidth,
  fontupper=\ttfamily\footnotesize,
  enhanced,
}

\newboolean{showsection}
\setboolean{showsection}{true}
\makeatletter
\@namedef{ver@everyshi.sty}{}
\makeatother

\definecolor{custom_green}{rgb}{0.0, 0.5, 0.0}
\definecolor{custom_red}{rgb}{1.0, 0.01, 0.24}
\definecolor{custom_blue}{HTML}{C9DAF7}
\definecolor{custom_purple}{HTML}{D9D1E9}
\definecolor{title_blue}{HTML}{204899}
\definecolor{cite_blue}{HTML}{044dc1}
\definecolor{cite_purple}{HTML}{7406a7}

\hypersetup{
    colorlinks = true,
    citecolor = {cite_blue},
    linkcolor = {cite_purple},
    urlcolor = {cite_purple},
}

\makeatletter
\def\mathcolor#1#{\@mathcolor{#1}}
\def\@mathcolor#1#2#3{%
  \protect\leavevmode
  \begingroup
    \color#1{#2}#3%
  \endgroup
}
\makeatother

\crefname{section}{Sec.}{Secs.}
\Crefname{section}{Section}{Sections}
\Crefname{table}{Table}{Tables}
\crefname{table}{Tab.}{Tabs.}
\Crefformat{equation}{#2Eq.\;(#1)#3}
\Crefformat{figure}{#2Figure #1#3}
\Crefformat{assumption}{#2Assumption #1#3}
\Crefname{assumption}{Assumption}{Assumptions}

\usepackage{crossreftools}
\makeatletter
\renewcommand\footnoterule{%
  \kern 15\p@
  \hrule \@width 2in \kern 2.6\p@
  \vspace{4pt}
}
\makeatother

\usepackage{graphicx}
\usepackage{amsmath}
\usepackage{amssymb}
\usepackage{mathtools}      
\usepackage{bm}
\usepackage{nicefrac}
\usepackage{dsfont}
\usepackage{bbm}

\usepackage{booktabs}
\usepackage{multirow}
\usepackage{makecell}
\usepackage{enumitem}
\usepackage{xcolor}
\usepackage{colortbl}       
\usepackage{tabularx}
\usepackage{listings}

\usepackage{caption}        
\usepackage{subcaption}
\usepackage{placeins}       
\usepackage{float}          
\usepackage{afterpage}

\usepackage{algorithm}
\usepackage{algpseudocode}

\usepackage{xspace}
\usepackage{url}
\usepackage{soul}           
\usepackage[most]{tcolorbox}
\usepackage{fvextra}
\usepackage{csquotes}
\usepackage{pifont}         

\definecolor{cornellred}{rgb}{0.7, 0.11, 0.11}
\definecolor{cadmiumgreen}{rgb}{0.0, 0.42, 0.24}
\definecolor{aliceblue}{rgb}{0.91, 0.94, 0.97}
\definecolor{darkblue}{rgb}{0.83, 0.89, 0.97}
\definecolor{Red7}{rgb}{0.941, 0.243, 0.243}
\definecolor{Green7}{RGB}{55, 178, 77}
\definecolor{Blue9}{rgb}{0.098,0.3,0.9}
\definecolor{checkblue}{RGB}{45, 85, 160}
\definecolor{crossred}{RGB}{180, 50, 50}
\definecolor{deltadown}{RGB}{190,70,70}
\definecolor{deltaup}{RGB}{40,110,170}
\sethlcolor{aliceblue}

\newcommand{\cmark}{\textcolor{checkblue}{\ding{51}}}
\newcommand{\xmark}{\textcolor{crossred}{\ding{55}}}

\newcommand{\sname}{ToaSt\xspace}

\newsavebox\archboxa
\newsavebox\archboxb
\newlength\archmaxh

\usepackage{silence}
\makeatletter
\renewcommand\fs@ruled{\def\@fs@cfont{\bfseries}\let\@fs@capt\floatc@ruled
  \def\@fs@pre{{\normalcolor\hrule height.8pt depth0pt}\kern2pt}%
  \def\@fs@post{\kern2pt{\normalcolor\hrule}\relax}%
  \def\@fs@mid{\kern2pt{\normalcolor\hrule}\kern2pt}%
  \let\@fs@iftopcapt\iftrue}
\makeatother

\title{ToaSt: Touch as a State for Agentic Robot Manipulation}
\makeatletter\newcommand{\thetitle}{\@title}\makeatother

\reportnumber{}
\paperurl{https://jaewony-agilab.github.io/ToaSt/}

\author[1,2]{Jaewon Youm}
\author[1]{Jimin Lee}
\author[1]{Jinwoo Shin}

\affil[1]{KAIST}
\affil[2]{Physics Sim Lab}

\begin{abstract}
Frontier vision-language models (VLMs) such as GPT-6 Astra have recently emerged as capable robotic agents, but it remains unclear how best to provide them with tactile sensing, which is essential for contact-rich manipulation. While recent work shows that providing raw tactile images directly to the VLM improves performance, doing so increases the cost of every decision. More fundamentally, raw tactile images are poorly suited for code-generating robotic agents as programs cannot directly evaluate or branch on raw images. To address these limitations, we introduce \sname{} (Touch as a State), where a trained tactile interpreter maps each tactile image into a compact physical state that the VLM can read as text and that its code can use directly. We integrate \sname{} into a direct-action agent, in which the VLM outputs robot actions itself, and a Code-as-Policies (CaP) agent, in which the VLM writes code that composes robot primitives. 
Across 16 simulated tasks on the UniVTAC and OpenViTac benchmarks, \sname{} improves the success rate of CaP agents over raw tactile images from 73.6\% to 85.3\% with GPT-6 Astra and from 78.9\% to 96.7\% with Claude Fable 5.2, while reducing the cost per episode by 15\% and 31\%, respectively.
Beyond these benchmarks, we introduce two reactive tasks in which the simulation continues running while the VLM is queried.
The CaP agent with \sname{} reacts to tactile feedback in closed loop during execution, raising the success rate over raw tactile images from 60\% to 95\% and from 0\% to 85\%, with 3.0$\times$ and 2.4$\times$ fewer VLM calls, respectively.
\end{abstract}

\begin{document}

{\hfuzz=30pt \hbadness=10000 \maketitle\par}

\begin{figure}[ht]
  \centering
  \includegraphics[width=1.0\linewidth]{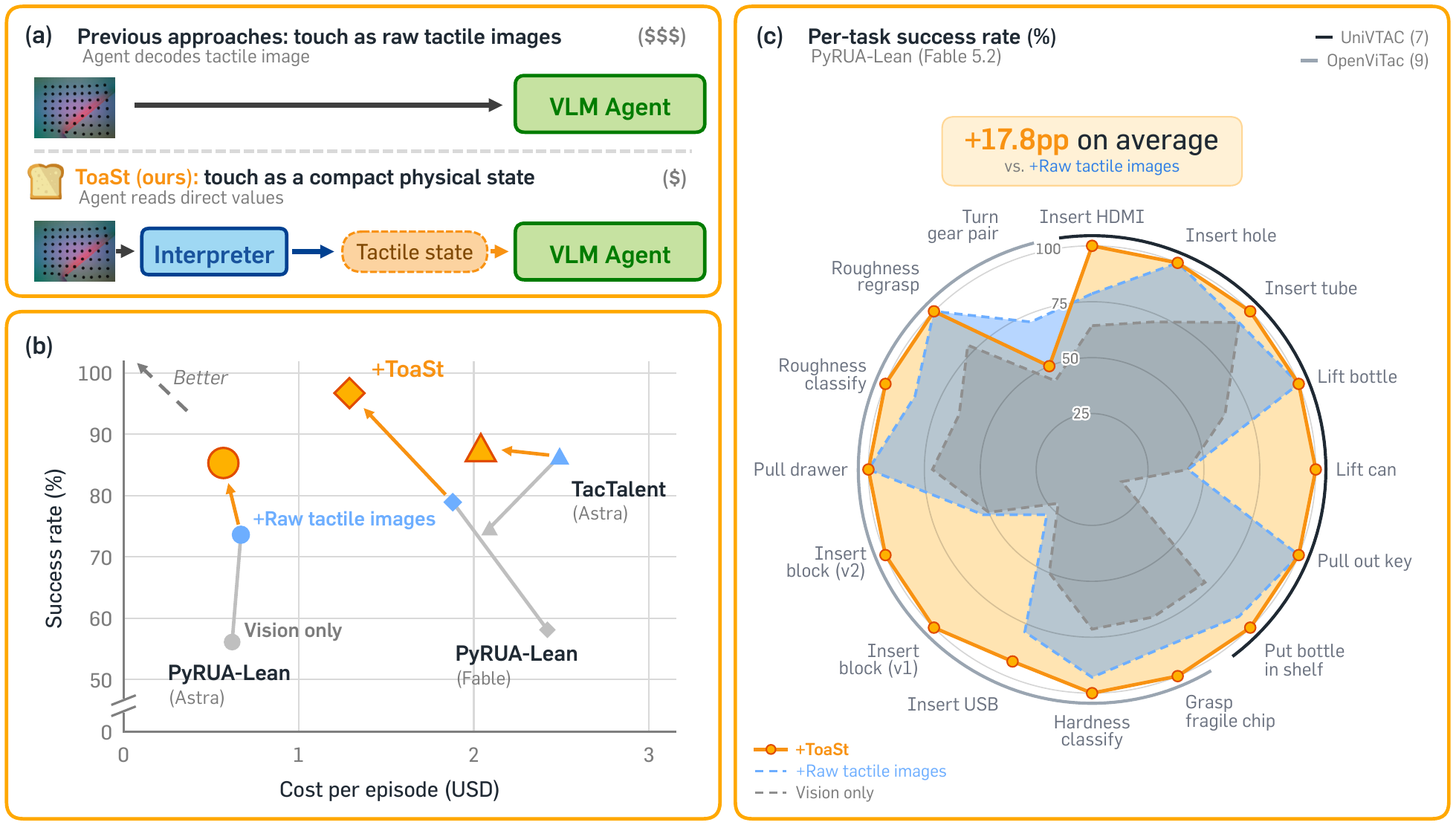}
  \caption{\textbf{Touch as a state.} (a) Previous approaches place raw tactile images in the agent's input at every query, whereas \sname{} converts each tactile image into a compact physical state with a tactile interpreter. (b) Success rate against cost across UniVTAC and OpenViTac. \sname{} reaches the highest success rate and the lowest cost within each framework. (c) Per-task success rate of PyRUA-Lean (Fable 5.2) across all 16 tasks. \sname{} matches or exceeds raw tactile images on 15 of 16 tasks and raises the average success rate by 17.8 percentage points.}
  \label{fig:teaser}

\end{figure}

\section{Introduction}
\label{sec:intro}

Frontier vision-language models (VLMs) such as GPT-6 Astra~\citep{openai2026gpt6astra} can now act as robotic agents off the shelf, performing competitively with learned policies on manipulation benchmarks~\citep{team2026systematically, team2026has, zhang2026unexpected, chen2026robodojo, zhou2025libero, yang2026robolab}. 
Recently, these agents have been extended with tactile sensing~\citep{yang2026gpt, wang2026embodied, wang2026gpt}, where raw images from vision-based tactile sensors are given to the VLM both as observations and within in-context learning demonstrations. 
Tactile feedback improves manipulation in these works, especially on contact-rich tasks where vision alone is insufficient. 

However, providing touch as raw images has limitations that depend on how the agent controls the robot.
In \emph{direct-action agents}, where the VLM itself outputs low-level robot actions such as end-effector or joint commands~\citep{zhang2026unexpected, liu2026roboicl}, every tactile image must pass through the VLM.
This raises the input tokens per query by 27\% and the cost per episode by 19\% in our evaluation (see Supp.~\ref{sec:supp_cost}).
\emph{Code-as-Policies (CaP) agents}, in which the VLM writes code that composes robot primitives~\citep{liang2023code, huang2026scaling, wang2026sear, si2026fewer}, face a more fundamental limitation.
Code cannot read contact state from a raw tactile image, since existing agent frameworks provide no function that extracts it. Even basic behaviors, such as lowering a gripper until contact, therefore require additional VLM queries.

To this end, we propose \sname{} (Touch as a State), a simple approach that decouples tactile perception from agent reasoning via a trained tactile interpreter that maps each tactile image to a compact set of numerical values (\cref{fig:teaser}). We integrate \sname{} into two representative agents, the direct-action agent TacTalent~\citep{yang2026gpt} and the CaP agent PyRUA-Lean~\citep{si2026fewer} (\cref{fig:architecture}). For TacTalent, the tactile state serves as a drop-in replacement for raw tactile images in both observations and few-shot demonstrations. For PyRUA-Lean, we add a perception primitive that returns the tactile state and make the motion and gripper primitives tactile-reactive, so the generated code reacts to touch during execution without an additional VLM query.

We evaluate \sname{} on seven UniVTAC~\citep{chen2026univtac} tasks and nine OpenViTac~\citep{wu2026openvitac} tasks against vision-only and raw-tactile-image baselines (\cref{sec:exp_main}).
For the CaP agent, \sname{} raises the success rate over raw tactile images from 73.6\% to 85.3\% with GPT-6 Astra and from 78.9\% to 96.7\% with Claude Fable 5.2~\citep{anthropic2026fable52}, while reducing the cost per episode by 15\% and 31\%, respectively. For the direct-action agent it achieves comparable success at 18\% lower cost (\cref{sec:exp_main,sec:exp_cost}). \sname{} also lets the CaP agent react to touch in real time on two live simulation tasks, raising success over raw tactile images from 60\% to 95\% and from 0\% to 85\% with 3.0$\times$ and 2.4$\times$ fewer VLM calls.

We highlight the main contributions of this paper below.
\begin{itemize}
    \item We identify raw tactile images as an inefficient representation of tactile information for VLM agents.
    \item We propose \sname{}, which presents touch as a compact physical state produced by a trained tactile interpreter.
    \item On UniVTAC and OpenViTac, \sname{} improves the success rate of the CaP agent and the direct-action agent over raw tactile images with two frontier VLMs (GPT-6 Astra and Claude Fable 5.2) at lower cost.
    \item We show that \sname{} enables a CaP agent to respond to contact directly within its own code, unlocking reactive tasks where delayed responses cause failure and achieving substantially higher success rates at lower cost.
\end{itemize}
\section{Related Work}
\label{sec:related}

\paragraph{Vision-language models (VLMs) as robotic agents.}
Robotic agents built on frontier VLMs differ mainly in how the VLM controls the robot. Direct-action agents query the VLM at every decision point for low-level actions, conditioning it on demonstrations and an interaction memory of their own past actions and outcomes~\citep{liu2026roboicl, cheng2026context}. Code-as-Policies (CaP) agents instead have the VLM write code using perception and control primitives, following the CaP paradigm~\citep{liang2023code}. Some of these CaP agents evolve a single program offline through repeated execution in the environment, after which it runs without further queries~\citep{huang2026scaling, wang2026sear}. Others follow CodeAct~\citep{wang2024executable} and use executable code as the action space of an interactive loop, querying the VLM only between code cells~\citep{si2026fewer}. In this paper, we refer to agents of this interactive setting as CaP agents. \sname{} is complementary to these designs and to works that improve the APIs, tools, and memory exposed to the agent~\citep{qu2026roboharness, li2026racap}, as it changes only how tactile information is represented when it reaches the agent.

\paragraph{Sensing beyond vision for robotic agents.}
Prior work has provided additional sensing to robotic agents from different perspectives. One line of work places raw sensor data directly in the VLM's context, as in agents that receive tactile images as observations and demonstrations~\citep{wang2026gpt, wang2026embodied, yang2026gpt}. GPT-as-Tactile-Policy~\citep{wang2026gpt} accompanies these images with indentation statistics and marker displacements, yet the images remain in the agent's context at every query. Another line exposes processed measurements through perception tools, as in Robo-Harness K1~\citep{li2026robo}, which lets the agent query calibrated depth instead of estimating it from images. Earlier agents similarly exposed force-thresholded primitives to code generation~\citep{burns2024genchip}. \sname{} instead brings this kind of in-program feedback to vision-based tactile sensors, whose images must first be interpreted before code can act on them. To the best of our knowledge, \sname{} is the first to expose vision-based tactile sensing to agents as a queryable physical state that their code can utilize during execution. 

\paragraph{Tactile representation learning.}
Several works learn general-purpose representations of tactile signals. Sparsh~\citep{higuera2024sparsh} and AnyTouch~\citep{feng2025anytouch} pretrain encoders across multiple vision-based tactile sensors, and UniVTAC~\citep{chen2026univtac} trains a visuo-tactile encoder in simulation with privileged supervision such as contact depth, marker displacement, and object pose. These encoders produce latent embeddings intended for downstream learned policies. In contrast, \sname{} builds on the UniVTAC encoder to output explicit physical values that an agent can read and that its code can branch on.

\section{Method}
\label{sec:method}

We now present \sname{}, which provides an agent with touch as a compact physical state.
We denote the raw tactile images of the two gripper pads at a query point by $I^{\text{tac}}$, and the tactile interpreter by $\Phi$, so that the tactile state is $s = \Phi(I^{\text{tac}})$. 
We first describe the tactile sensor, then the tactile interpreter that produces $s$ (\cref{sec:method_interpreter}), and finally how $s$ is integrated into a direct-action agent (\cref{sec:method_direct}) and a Code-as-Policies (CaP) agent (\cref{sec:method_codeact}).

\paragraph{Tactile sensing.}
All tactile observations in this work come from a simulated GelSight Mini~\citep{yuan2017gelsight}, rendered with the TacEx~\citep{nguyen2024tacex} implementation within the UniVTAC~\citep{chen2026univtac} framework. The GelSight Mini is a vision-based tactile sensor that uses an internal camera to image a soft elastomer pressed against the object~\citep{yuan2017gelsight}. When the gel is pressed against an object, its deformation shows where and how deeply the contact occurs.
Markers printed on the gel surface move when the object pulls or slides along the gel, so their displacement shows shear and slip.
Thus, while the image captures contact, depth, shear, and slip, none are exposed explicitly, which motivates extracting them before the image reaches the agent.

\subsection{Tactile Interpreter}
\label{sec:method_interpreter}

\begin{wrapfigure}{r}{0.48\textwidth}
  \vspace{-2.7\baselineskip}
  \centering
  \includegraphics[width=\linewidth]{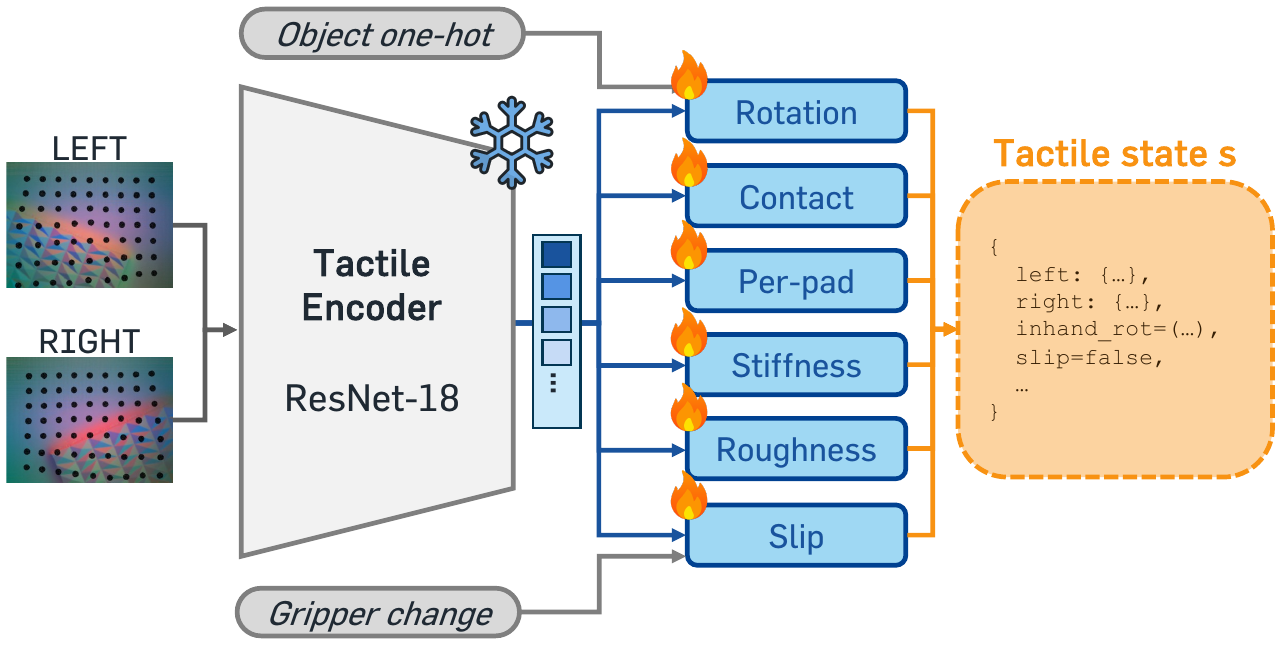}
  \caption{\textbf{Tactile Interpreter Architecture.} Tactile images are processed by the frozen UniVTAC encoder, and trained MLP heads map the resulting features to the tactile state.
  }
  \label{fig:interpreter}
  \vspace{-0.8\baselineskip}
\end{wrapfigure}

The tactile interpreter $\Phi$ maps the tactile images of the two gripper pads to a compact set of physical quantities (\cref{fig:interpreter}). It consists of the frozen ResNet-18~\citep{he2016deep} encoder released with UniVTAC~\citep{chen2026univtac}, followed by six separately trained MLP heads. We use the UniVTAC encoder for two reasons. First, it was trained on images from the same simulated GelSight Mini that produces our observations. Second, it was trained to predict contact depth and marker displacement, which are the same signals that our heads turn into indentation, shear, and slip. Each quantity describes the contact in physical terms rather than in terms of a specific task, so the interpreter serves all tasks in both benchmarks.

\paragraph{Inputs.}
The encoder processes each pad's tactile image separately, producing a 512-dimensional feature vector per pad. To capture how the gel has changed rather than only its current appearance, the heads also receive differences between the current feature and up to three reference features. These are extracted from the pad's no-contact image at the start of the episode, from the first frame of the current contact as determined by the contact head, and from the previous reading. Each head uses the references relevant to its quantity (Supp.~\ref{sec:supp_interpreter}), and all heads additionally receive the gripper opening in millimeters.

\paragraph{Heads.}
Each head is an independently trained MLP that maps the encoder features to one group of physical quantities. The contact head detects whether each pad is in contact, and the per-pad head estimates each pad's indentation depth, contact centroid, and shear displacement. The slip head detects whether the grasped object slips between consecutive readings, using the change in gripper opening and the commands executed in between in addition to the tactile features. The rotation head estimates the in-hand orientation of the grasped object, up to the $180^\circ$ symmetry about the gripper's closing axis. Since orientation is only defined relative to an object's canonical frame, it is the only head conditioned on object identity, given as a one-hot vector over the 12 objects utilized in our evaluation. Finally, two heads estimate the stiffness and surface roughness of the contacted object. Further details on each head and the accuracy of the trained interpreter are provided in Supp.~\ref{sec:supp_interpreter} and Supp.~\ref{sec:supp_data}.

\paragraph{Training data.}
The dataset contains about 3K simulated episodes and 767K frames. We split it by seed, using 80\% to train the tactile interpreter and holding out the remaining 20\%. To cover contacts beyond those in the benchmark tasks, we collect data from four sources. First, we re-run the scripted experts released with UniVTAC~\citep{chen2026univtac} and OpenViTac~\citep{wu2026openvitac} and record their tactile observations. Second, we run our own scripted closed-loop controllers on UniVTAC. The UniVTAC data from these two sources spans five of the seven tasks. Third, we collect playground data independent of any task, where an object is placed in the gripper and moved through a grid of grasps, grip strengths, and motions, along with empty-gripper motions that serve as no-contact examples. Fourth, we vary the stiffness and bump height of the blocks in OpenViTac's hardness and roughness tasks to supervise the stiffness and roughness heads. All labels are computed from the simulator state, such as indentation and shear from the surface nodes of the finite-element gel model and slip from the motion of the grasped object relative to the pads. Data from the benchmark tasks uses random seeds disjoint from all evaluation seeds, and none of it overlaps with the few-shot demonstrations used by TacTalent. Details on data collection, labeling, and training are given in Supp.~\ref{sec:supp_data}.

\subsection{Integration into Direct-Action Agents}
\label{sec:method_direct}
\begin{wrapfigure}{r}{0.48\textwidth}
\vspace{-2.1\baselineskip}
\begin{minipage}{0.48\textwidth}
\begin{algorithm}[H]
\caption{\sname{} in a direct-action agent}
\label{alg:eef_loop}
\begin{algorithmic}[1]
\Require agent $\pi$, interpreter $\Phi$, instruction $\ell$, demonstrations $\mathcal{D}$
\State $\tilde{\mathcal{D}} \gets \mathcal{D}$ with each tactile image $I^{\text{tac}}$ replaced by $\Phi(I^{\text{tac}})$
\State initialize $\Phi$ with no-contact readings $I_0^{\text{tac}}$, \ $\mathcal{M} \gets \emptyset$
\For{$k = 0, 1, \dots$ until the episode ends}
    \State observe $I_k^{\text{cam}}, q_k, I_k^{\text{tac}}$
    \State $s_k \gets \Phi(I_k^{\text{tac}})$
    \State $a_k \gets \pi(\ell, \tilde{\mathcal{D}}, \mathcal{M}, I_k^{\text{cam}}, q_k, s_k)$
    \State $e_k \gets \textsc{Execute}(a_k)$
    \State $\mathcal{M} \gets \textsc{Update}(\mathcal{M}, (I_k^{\text{cam}}, q_k, s_k, a_k, e_k))$
\EndFor
\end{algorithmic}
\end{algorithm}
\end{minipage}
\vspace{-0.2\baselineskip}
\end{wrapfigure}

We build on TacTalent~\citep{yang2026gpt}, which uses the closed-loop in-context framework of RoboICL~\citep{liu2026roboicl} (\cref{fig:architecture_direct}). At each decision point $k$, the agent $\pi$ receives the task instruction $\ell$, demonstrations $\mathcal{D}$, an interaction memory $\mathcal{M}$, and the current observation $o_k = (I_k^{\text{cam}}, q_k, I_k^{\text{tac}})$, which consists of camera images $I_k^{\text{cam}}$, proprioception $q_k$, and the raw tactile images $I_k^{\text{tac}}$ of both pads. Note that the memory $\mathcal{M}$ retains observations and actions only at evenly spaced points of the episode and otherwise keeps the agent's own short execution notes. After receiving these inputs, the agent $\pi$ then outputs a chunk of Cartesian end-effector actions with gripper commands. \sname{} keeps the core prompting, demonstrations, and memory logic unchanged and replaces only the tactile input. We replace $I_k^{\text{tac}}$ at every decision point with the tactile state $s_k = \Phi(I_k^{\text{tac}})$. For brevity, this notation omits the gripper opening and reference readings that $\Phi$ also receives. We apply the same conversion offline to the demonstrations, and the memory stores tactile states as part of past observations, so all three share one representation. The full loop is given in \cref{alg:eef_loop}.

\subsection{Integration into Code-as-Policies (CaP) Agents}
\label{sec:method_codeact}
\begin{wrapfigure}{r}{0.48\textwidth}
\vspace{-2.1\baselineskip}
\begin{minipage}{0.48\textwidth}
\begin{algorithm}[H]
\caption{\sname{} in a CaP agent}
\label{alg:cap_loop}
\begin{algorithmic}[1]
\Require agent $\pi$, interpreter $\Phi$, instruction $\ell$
\State initialize $\Phi$ with no-contact readings $I_0^{\text{tac}}$, \ $\mathcal{H} \gets \emptyset$
\For{$k = 0, 1, \dots$ until done or turn budget}
    \State $c_k \gets \pi(\ell, \mathcal{H})$
    \State $y_k \gets \textsc{Run}(c_k)$
    \State $\mathcal{H} \gets \mathcal{H} \cup \{(c_k, y_k)\}$
\EndFor
\end{algorithmic}
\end{algorithm}
\end{minipage}
\vspace{-0.7\baselineskip}
\end{wrapfigure}

\begin{figure*}[t]
  \centering
  \sbox\archboxa{\includegraphics[width=0.49\textwidth]{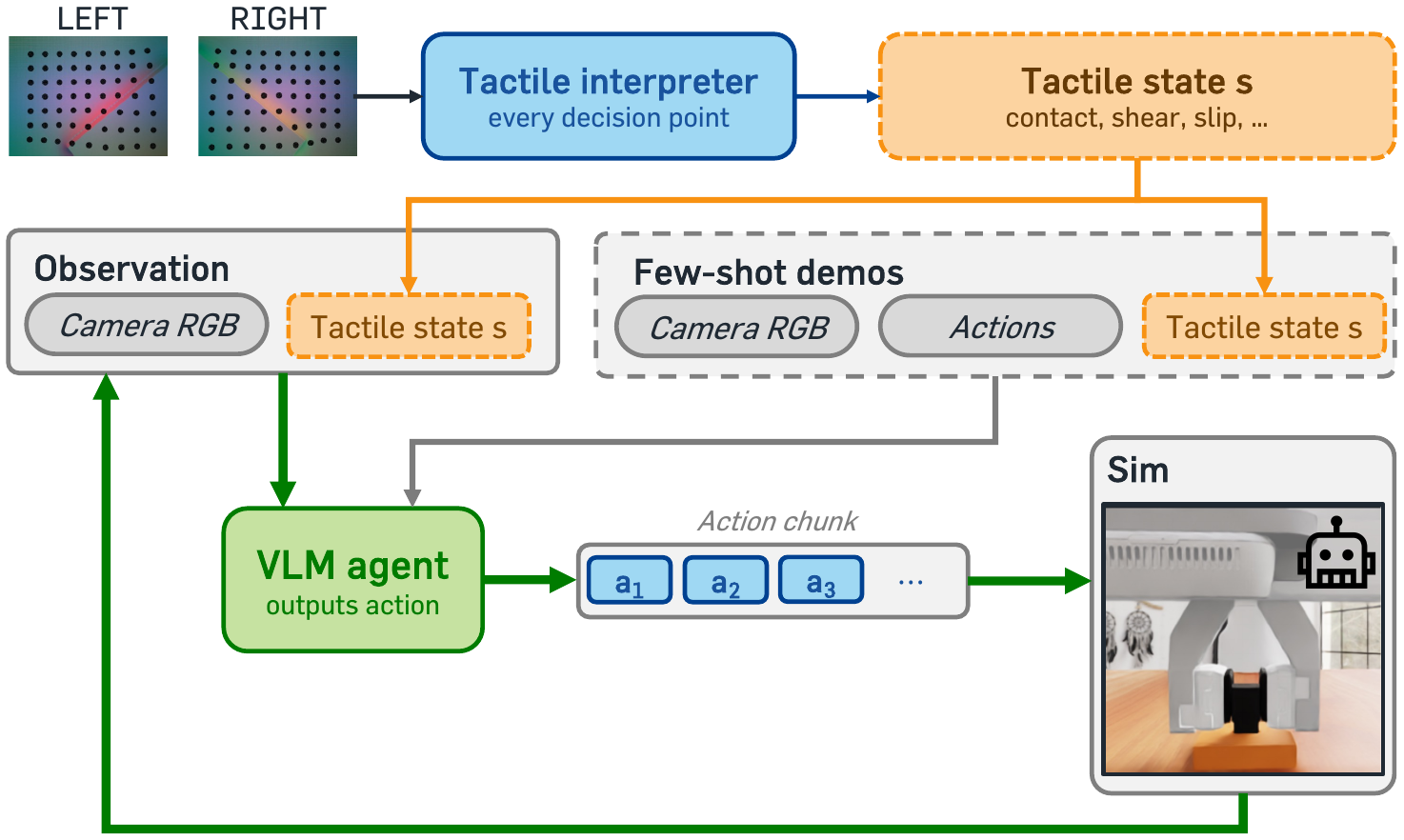}}%
  \sbox\archboxb{\includegraphics[width=0.49\textwidth]{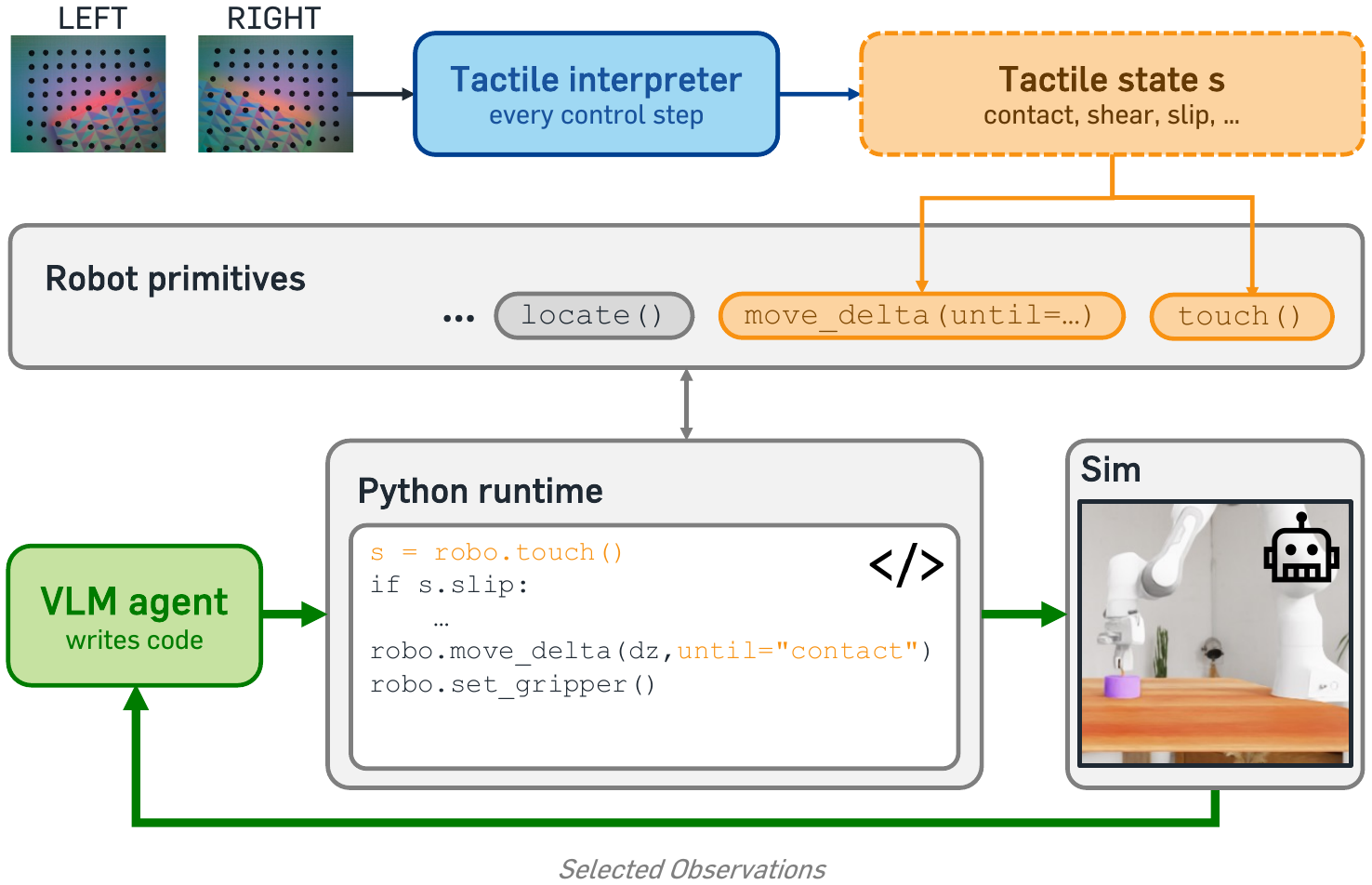}}%
  \setlength\archmaxh{\ht\archboxa}%
  \ifdim\ht\archboxb>\archmaxh \setlength\archmaxh{\ht\archboxb}\fi
  \begin{subfigure}[t]{0.49\textwidth}
    \vspace{0pt}
    \parbox[b][\archmaxh][t]{\linewidth}{\centering\usebox\archboxa}
    \caption{Direct-action agent }
    \label{fig:architecture_direct}
  \end{subfigure}\hfill
  \begin{subfigure}[t]{0.49\textwidth}
    \vspace{0pt}
    \parbox[b][\archmaxh][t]{\linewidth}{\centering\usebox\archboxb}
    \caption{Code-as-Policies (CaP) agent}
    \label{fig:architecture_cap}
  \end{subfigure}
  \caption{\textbf{\sname{} presents tactile sensing to agents as a compact physical state.} (a) In a direct-action agent, the state replaces tactile images in both observations and the few-shot demonstrations. 
  (b) In a CaP agent, the agent reads the state through \texttt{robo.touch()}, and motion primitives such as \texttt{move\_delta} query the interpreter at every control step, so the code can react to contact without another VLM query.}
  \label{fig:architecture}
\vspace{-0.4cm}
\end{figure*}

We build on PyRUA-Lean~\citep{si2026fewer}, which exposes the primitives of RPent~\citep{zhang2026harness} through an interactive Python interface (\cref{fig:architecture_cap}). At each turn $k$, the agent $\pi$ writes a code cell $c_k$ given the task instruction $\ell$ and the history $\mathcal{H}$ of all previous cells and their printed outputs. Each cell runs in a persistent session, where it can chain the primitives of a robot object \texttt{robo}, branch on their results, and retry locally without another query. We exclude PyRUA-Lean's VLA primitives so that performance depends only on the agent's code and the tactile representation.

\sname{} adds tactile sensing to this framework in two ways. First, the perception primitive \texttt{robo.touch()} returns the current tactile state $s = \Phi(I^{\text{tac}})$ as a structured object whose fields are the physical quantities predicted by the interpreter heads (\cref{sec:method_interpreter}), which the agent can print, store, and branch on like any other primitive result. The agent names the held object when calling it, which provides the object identity for the rotation head. Second, the motion and gripper primitives \texttt{move\_to}, \texttt{move\_delta}, and \texttt{set\_gripper} take an optional \texttt{until} condition on the tactile state. Each executes its command in small increments, queries $\Phi$ at every control step, and stops as soon as the condition holds, for example when both pads detect contact during a grasp. The full loop is given in \cref{alg:cap_loop}.

\section{Experiments}
\label{sec:experiments}

We design our experiments to investigate the following questions:
\begin{itemize}
    \item Does the tactile state improve success over raw tactile images across diverse agent frameworks (\cref{sec:exp_main})?
    \item Is it cheaper than raw tactile images 
    (\cref{sec:exp_cost})?
    \item Which parts of the tactile state and of its training data
    drive the gains (\cref{sec:exp_ablation})?
    \item Does the interpreter transfer to objects unseen in training (\cref{sec:unseen_objects})?
    \item Does \sname{} improve success on reactive tasks, where the simulation continues running while the VLM is queried (\cref{sec:exp_live})?
\end{itemize}

\begin{figure*}[t]
  \centering
  \includegraphics[width=\textwidth]{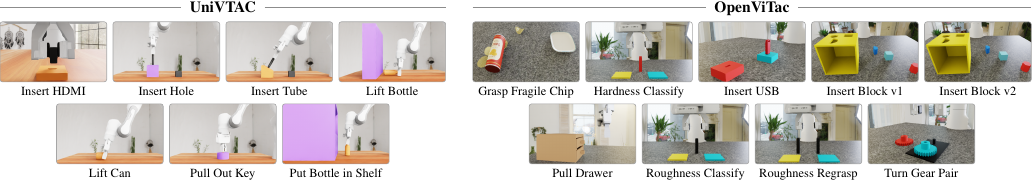}
  \caption{\textbf{Simulated manipulation tasks from two benchmarks.} We use 7 tasks from UniVTAC~\citep{chen2026univtac}, and 9 tasks from OpenViTac~\citep{wu2026openvitac}. The tasks span insertion, pulling, fragile-object grasping, and hardness and roughness classification.}
  \label{fig:tasks}
\end{figure*}

\paragraph{Benchmarks and tasks.}
We evaluate on UniVTAC~\citep{chen2026univtac} and OpenViTac~\citep{wu2026openvitac}, both of which simulate a GelSight Mini with TacEx~\citep{nguyen2024tacex} (\cref{fig:tasks}). Since OpenViTac renders the gel with a different backlight, we port the UniVTAC sensor configuration into OpenViTac so that both benchmarks share one tactile image distribution. We evaluate seven of the eight UniVTAC tasks and nine of the eleven OpenViTac tasks. Following the findings of TacTalent~\citep{yang2026gpt}, we leave out one task that vision alone already solves, and two weight-discrimination tasks where the difference in object weight is not distinguishable in the tactile images (Supp.~\ref{sec:supp_tasks}).

\paragraph{Settings.}
We compare \sname{} on a direct-action agent and a CaP agent against a vision-only setting and a raw-tactile setting. For the direct-action agent, these correspond to the base and visuo-tactile TacTalent settings~\citep{yang2026gpt}, which we run with its official implementation. We reuse its released few-shot demonstrations on UniVTAC and re-collect them on OpenViTac under the ported sensor configuration. For the CaP agent, the vision-only setting uses the base PyRUA-Lean~\citep{si2026fewer}. The raw-tactile setting additionally exposes raw tactile images as extra views, which the agent can request via \texttt{robo.show()} for its next query. Note that all tactile perception in this setting happens in the VLM and outside the code. As the VLM backbone, we use GPT-6 Astra with extra-high reasoning effort for both agents in all settings, and additionally evaluate the CaP agent with Claude Fable 5.2 at low reasoning effort on a subset of the episodes (Supp.~\ref{sec:supp_eval}).

\providecolor{toastfill}{HTML}{FDEBD3}
\providecolor{toastink}{HTML}{C2410C}
\newcolumntype{I}{!{\vrule width 1pt}}
\newcolumntype{L}{!{\color{black!30}\vrule width 0.4pt}}
\newcommand{\add}[1]{\hspace{0.8em}+ #1}
\newcommand{\ours}{\rowcolor{toastfill}\textcolor{toastink}{\add{\sname{} (ours)}}}

\begin{table*}[t]
  \centering
  \small
  \caption{\textbf{Main results.} Mean cost and VLM time per episode, and success rate (SR) over all episodes (\%), on (a) UniVTAC and (b) OpenViTac. The first row of each block uses vision only. Each + row adds one tactile input to it, either the raw tactile images or the interpreter's physical state from \sname{} (ours, shaded). Bold marks the best setting in each block. Astra rows use 140 and 220 episodes per setting on UniVTAC and OpenViTac, and Fable rows use subsets of 98 and 148 episodes. $^\dagger$TacTalent vision-only and raw-tactile rows include episodes reused from its published run, which have estimated costs and no recorded VLM time, so its VLM time uses only the newly run episodes.}
  \label{tab:main_results}
  \label{tab:main_sr}
  \label{tab:main_eff}
  \setlength{\tabcolsep}{4pt}
  \begin{subtable}{0.495\textwidth}
    \centering
    \caption{UniVTAC}
    \label{tab:univtac}
    \begin{tabular}{lccc}
      \toprule
      Framework (Model) & Cost (\$) & VLM time (s) & SR (\%) \\
      \midrule
      PyRUA-Lean (Astra) & \textbf{0.50} & 187 & 52.9 \\
      \add{raw tactile images} & 0.59 & 217 & 79.3 \\
      \ours & \textbf{0.50} & \textbf{156} & \textbf{90.7} \\
      \midrule
      PyRUA-Lean (Fable) & 1.73 & 410 & 60.2 \\
      \add{raw tactile images} & 1.27 & 298 & 86.7 \\
      \ours & \textbf{0.85} & \textbf{200} & \textbf{100.0} \\
      \midrule
      TacTalent$^\dagger$ (Astra) & 1.92 & 287 & 70.7 \\
      \add{raw tactile images} & 2.17 & 287 & 93.6 \\
      \ours & \textbf{1.78} & \textbf{227} & \textbf{95.0} \\
      \bottomrule
    \end{tabular}
  \end{subtable}%
  \hfill
  \begin{subtable}{0.495\textwidth}
    \centering
    \caption{OpenViTac}
    \label{tab:openvitac}
    \begin{tabular}{lccc}
      \toprule
      Framework (Model) & Cost (\$) & VLM time (s) & SR (\%) \\
      \midrule
      PyRUA-Lean (Astra) & 0.70 & 294 & 58.2 \\
      \add{raw tactile images} & 0.71 & 287 & 70.0 \\
      \ours & \textbf{0.61} & \textbf{211} & \textbf{81.8} \\
      \midrule
      PyRUA-Lean (Fable) & 2.88 & 710 & 56.8 \\
      \add{raw tactile images} & 2.29 & 576 & 73.6 \\
      \ours & \textbf{1.58} & \textbf{382} & \textbf{94.6} \\
      \midrule
      TacTalent$^\dagger$ (Astra) & \textbf{2.20} & 467 & 77.3 \\
      \add{raw tactile images} & 2.69 & 405 & 81.8 \\
      \ours & 2.21 & \textbf{363} & \textbf{83.2} \\
      \bottomrule
    \end{tabular}
  \end{subtable}
\end{table*}

\subsection{Main Results}
\label{sec:exp_main}
\Cref{tab:univtac,tab:openvitac} summarize the success rates of both frameworks under the three observation settings. Across all configurations, \sname{} achieves the highest success rate on both benchmarks. For PyRUA-Lean with GPT-6 Astra, the tactile state improves the success rate over raw tactile images by 11.4 points on UniVTAC and 11.8 points on OpenViTac, raising the overall success rate from 73.6\% to 85.3\%. These gains become more pronounced with Claude Fable 5.2, where the tactile state raises the success rate from 86.7\% to 100\% on UniVTAC and from 73.6\% to 94.6\% on OpenViTac, succeeding in every episode on 14 of the 16 tasks. For TacTalent, the tactile state improves over raw tactile images by 1.4 points on both benchmarks, and over vision only by 24.3 and 5.9 points on UniVTAC and OpenViTac, respectively. We attribute the larger gains for PyRUA-Lean to its ability to act on the tactile state within its code, which raw tactile images do not allow. More detailed analysis, including per-task success rates, is included in Supp.~\ref{sec:supp_results}.

\subsection{Cost Analysis}
\label{sec:exp_cost}

\begin{figure*}[t]
    \centering
    \includegraphics[width=\linewidth]{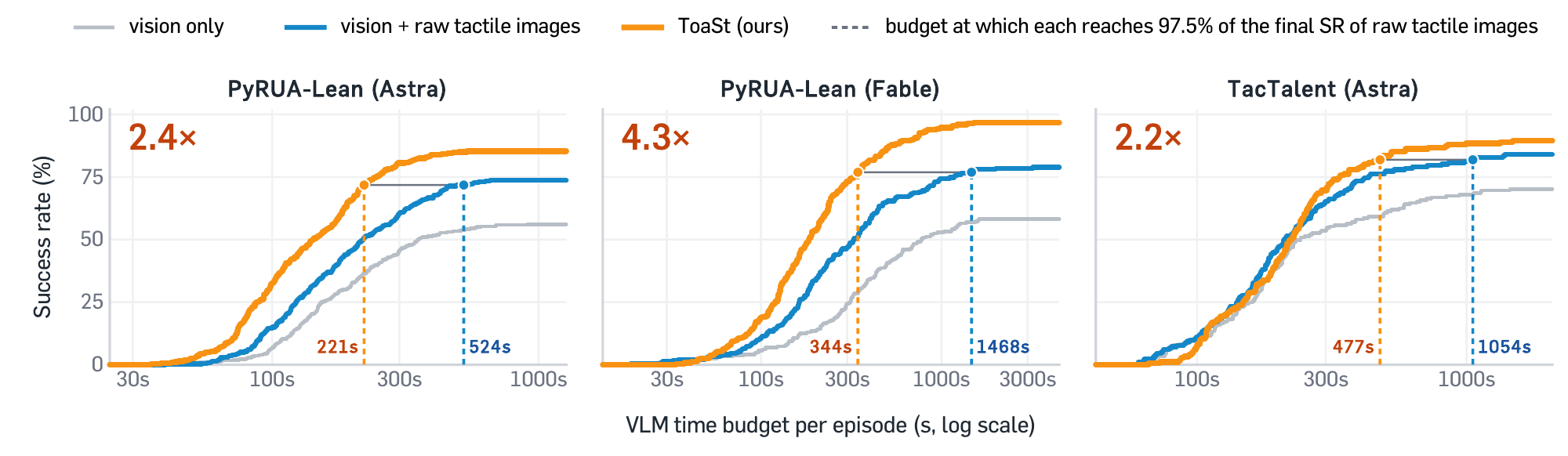}
    \vspace{-1.5em}
    \caption{
        \textbf{Success rate under a VLM time budget.}
        We report the fraction of episodes that succeed within a given per-episode VLM time budget for three agent configurations.
        Dashed lines mark the budget at which each method reaches 97.5\% of the final success rate of raw tactile images.
        \sname{} reaches this level with 2.2$\times$ to 4.3$\times$ less VLM time, and it attains a higher final success rate in every configuration.
    }
    \label{fig:budget_curve}
\end{figure*}

\paragraph{The tactile state is cheaper and faster than raw tactile images.}
As shown in \cref{tab:univtac,tab:openvitac}, replacing raw tactile images with the tactile state reduces the cost per episode by 15\% to 31\% and the VLM time by 14\% to 33\% across TacTalent, PyRUA-Lean with Astra, and PyRUA-Lean with Fable 5.2.
Combined with its higher success rate, the tactile state lowers the cost per success of PyRUA-Lean by 26\% with Astra and 44\% with Fable 5.2.
\cref{fig:budget_curve} shows that the gap widens when we fix a
target success rate instead of averaging over episodes.
The tactile state reaches 97.5\% of the final success rate of raw
tactile images with 2.2$\times$ to 4.3$\times$ less VLM time, and
attains a higher final success rate in every configuration.

\subsection{Ablation Studies}
\label{sec:exp_ablation}

\paragraph{Only the full tactile state generalizes across tasks.}
We test whether a single value of the tactile state is sufficient for the agent, or whether the full state is needed. Based on which values the agent reads in each task, we group the 16 tasks into three clusters (Supp.~\ref{sec:supp_interpreter_analysis}) and select one task from each, namely \texttt{insert\_block\_v1}, \texttt{grasp\_fragile\_chip}, and \texttt{hardness\_classify}. The values that characterize their clusters are in-hand rotation, indentation depth, and stiffness, respectively. We reduce the tactile state to each of these values in turn and run every reduced state on all three tasks, using the same 20 episodes per task with GPT-6 Astra.

As shown in \cref{tab:single_value}, a single value is effective on tasks whose physical demand it matches. In-hand rotation alone raises the success rate on \texttt{insert\_block\_v1} from 40\% to 100\%, and indentation or stiffness alone reaches 100\% on \texttt{hardness\_classify}. A matching value is also cheaper than the full state, lowering the cost per episode by up to 41\%, as the prompt is shorter and the agent finishes in fewer turns. However, no single value transfers to all three tasks. Indentation or stiffness alone reaches only 60\% on \texttt{insert\_block\_v1}, and no single value exceeds 85\% on \texttt{grasp\_fragile\_chip}. The full tactile state is the only setting that achieves at least 90\% success on every task. These results show that a single value can serve a specific task, whereas the full tactile state generalizes across tasks without selecting a value for each one.

\begin{table*}[!tb]
  \centering
  \small
  \setlength{\tabcolsep}{9.0pt}
  \caption{\textbf{Single-value ablation.} Success rate (SR, \%), cost per episode (\$), and cost per success (\$) of PyRUA-Lean with GPT-6 Astra over the same 20 episodes per task. Cost per success is the total cost divided by the number of successful episodes. Insert, Fragile, and Hardness indicate the \texttt{insert\_block\_v1}, \texttt{grasp\_fragile\_chip}, and \texttt{hardness\_classify} tasks, respectively. Each single-value row keeps only one value on every task. The values that characterize these tasks are the in-hand rotation, the indentation, and the stiffness, respectively.}
  \label{tab:single_value}
  \begin{tabular}{@{}lc|ccc|ccc|cc@{}}
    \toprule
                                   & \multicolumn{3}{c}{Insert} & \multicolumn{3}{c}{Fragile} & \multicolumn{3}{c}{Hardness} \\
    \cmidrule(lr){2-4}\cmidrule(lr){5-7}\cmidrule(l){8-10}
    Framework (Model)              & SR$\uparrow$ & Cost$\downarrow$ & \makecell{Cost per\\success$\downarrow$} & SR$\uparrow$ & Cost$\downarrow$ & \makecell{Cost per\\success$\downarrow$} & SR$\uparrow$ & Cost$\downarrow$ & \makecell{Cost per\\success$\downarrow$} \\
    \midrule
    PyRUA-Lean (Astra)             & 40           & 0.59          & 1.48          & 55          & 0.77          & 1.40          & 75           & 0.59          & 0.79 \\
    \hspace{0.6em}+ in-hand rotation only & 100 & 0.41 & 0.41 & 85 & 0.59 & 0.69 & 95 & 0.44 & 0.46 \\
    \hspace{0.6em}+ indentation only      & 60 & 0.40 & 0.67 & 80 & 0.56 & 0.70 & 100 & 0.25 & 0.25 \\
    \hspace{0.6em}+ stiffness only        & 60 & 0.44 & 0.74 & 70 & 0.49 & 0.70 & 100 & 0.18 & 0.18 \\
    \midrule
    \rowcolor{toastfill}
    \textcolor{toastink}{\hspace{0.6em}+ \sname{} (ours)} & 95 & 0.47 & 0.49 & 90 & 0.73 & 0.81 & 95 & 0.30 & 0.32 \\
    \bottomrule
  \end{tabular}
\end{table*}

\paragraph{Playground data beyond task recordings is necessary.}
\begin{table}[t]
    \centering
    \small
    \setlength{\tabcolsep}{8pt}
    \caption{\textbf{Ablation on interpreter training data.} Success rate (\%) of PyRUA-Lean with GPT-6 Astra on 20 episodes per task. Task and Playground indicate the data used to train the interpreter heads.}
    \label{tab:data_ablation}
    \begin{tabular}{@{}lcccccc@{}}
        \toprule
                                           & \multicolumn{2}{c}{Training data} & \multicolumn{4}{c}{Success rate (\%)} \\
        \cmidrule(lr){2-3}\cmidrule(l){4-7}
        Framework (Model)                  & Task   & Playground & Insert        & Fragile       & Hardness      & All           \\
        \midrule
        PyRUA-Lean (Astra)                 & --     & --         & 40.0          & 55.0          & 75.0          & 56.7          \\
        \hspace{0.6em}+ raw tactile images & --     & --         & 40.0          & 80.0          & 85.0          & 68.3          \\
        \midrule
        \hspace{0.6em}+ \sname{}           & \cmark & \xmark     & 70.0          & 80.0          & 65.0          & 71.7          \\
        \hspace{0.6em}+ \sname{}           & \xmark & \cmark     & \textbf{95.0} & \textbf{95.0} & 85.0          & 91.7          \\
        \rowcolor{toastfill}
        \textcolor{toastink}{\hspace{0.6em}+ \sname{} (ours)} & \cmark & \cmark & \textbf{95.0} & 90.0 & \textbf{95.0} & \textbf{93.3} \\
        \bottomrule
    \end{tabular}
\end{table}
Beyond recordings of the benchmark tasks, which we refer to as task recordings, we train the interpreter on playground data covering a broader range of contacts (\cref{sec:method_interpreter}). To test whether this data is necessary, we retrain all heads separately on task recordings and playground data, and evaluate PyRUA-Lean with \sname{} on the three tasks from the previous ablation. As shown in \cref{tab:data_ablation}, heads trained only on playground data match the full interpreter, achieving 91.7\% overall success, close to the 93.3\% of the full interpreter. In contrast, heads trained only on task recordings reach 71.7\%, close to raw tactile images (68.3\%). Their failures trace to contacts absent from task recordings. For example, experts grip the \texttt{hardness\_classify} blocks firmly, whereas the agent grips them gently, and the stiffness head reads the soft block as rigid in 6 of 10 episodes. Similarly, the contact head misses the light contact on the thin chip in \texttt{grasp\_fragile\_chip} in two episodes, so the agent continues closing the gripper and cracks it. These results indicate that the gain of \sname{} depends on training the interpreter beyond contacts in task recordings. We note that playground data also accounts for most training frames, so this ablation does not separate coverage from data volume (Supp.~\ref{sec:supp_data}).

\section{Additional Experiments}
\label{sec:additional_experiments}

\subsection{Generalization to Unseen Objects}
\label{sec:unseen_objects}

We evaluate whether the tactile interpreter in \sname{} generalizes to out-of-domain objects unseen during the training phase.

\paragraph{Setup.}
We construct three unseen objects, each departing from the training data in a different way. First, we vary the \emph{size}. The \texttt{lift\_can} task from UniVTAC randomizes can diameter among 40, 50, and 60\,mm, all seen during training, so we test a 35\,mm can. Second, we vary the \emph{texture} by testing a dimpled variant of the \texttt{insert\_block\_v1} block from OpenViTac on the same insertion task. 
Third, we vary the \emph{geometry} by mounting the same block on a cross-shaped peg that the robot must insert into a matching hole. 
None of these objects appear in the training data of the interpreter, and we use the interpreter of our main evaluation without retraining any head. We evaluate PyRUA-Lean with GPT-6 Astra using vision only and \sname{} on 20 episodes per object, with the episode seeds and settings of our main evaluation. Object visualizations and further details are given in Supp.~\ref{sec:supp_unseen}.

\paragraph{Results.} 
\begin{wraptable}{r}{0.48\textwidth}
\vspace{-0.1\baselineskip}
  \centering
  \small
  \caption{\textbf{\sname{} remains effective on unseen objects.} Success rate (\%, $\uparrow$) of PyRUA-Lean with GPT-6 Astra over 20 episodes per setting. Each object departs from the training data of the interpreter in size, texture, or geometry. The interpreter heads are not retrained.}
  \label{tab:unseen_objects}
  \setlength{\aboverulesep}{0pt}
  \setlength{\belowrulesep}{0pt}
  \renewcommand{\arraystretch}{1.15}
  \begin{adjustbox}{max width=\linewidth}
  \begin{tabular}{llc>{\columncolor{toastfill}[3pt][3pt]}c}
    \toprule
    Variation & Unseen object & Vision only & \textcolor{toastink}{+\sname{}} \\
    \midrule
    Size     & 35\,mm can      & 0.0  & \textbf{95.0} \\
    Texture  & Dimpled block   & 50.0 & \textbf{85.0} \\
    Geometry & Cross-peg block & 20.0 & \textbf{65.0} \\
    \midrule
    Average  &                 & 23.3 & \textbf{81.7} \\
    \bottomrule
  \end{tabular}
  \end{adjustbox}
\vspace{-0.8\baselineskip}
\end{wraptable}
As shown in \cref{tab:unseen_objects}, \sname{} outperforms the vision-only baseline across all three unseen objects, improving success by 95, 35, and 45 percentage points on the 35\,mm can, dimpled block, and cross-peg block, respectively. On the 35\,mm can and dimpled block, \sname{} achieves 95\% and 85\%, close to the 100\% and 95\% on the original objects in our main evaluation (Supp.~\ref{sec:supp_results}). \sname{} reaches 65\% on the cross-peg block. This is lower than on the original block because the insertion is inherently more difficult, as shown by the drop in the vision-only baseline. These results show that the interpreter generalizes to unseen objects without retraining its heads, provided pad-object contact remains similar to that of the trained objects. This suggests that training a single interpreter across a broad set of primitive geometries could yield an object-agnostic representation.

\begin{figure}[b]
    \centering
    \begin{subfigure}[t]{0.495\linewidth}
        \centering
        \includegraphics[width=\linewidth]{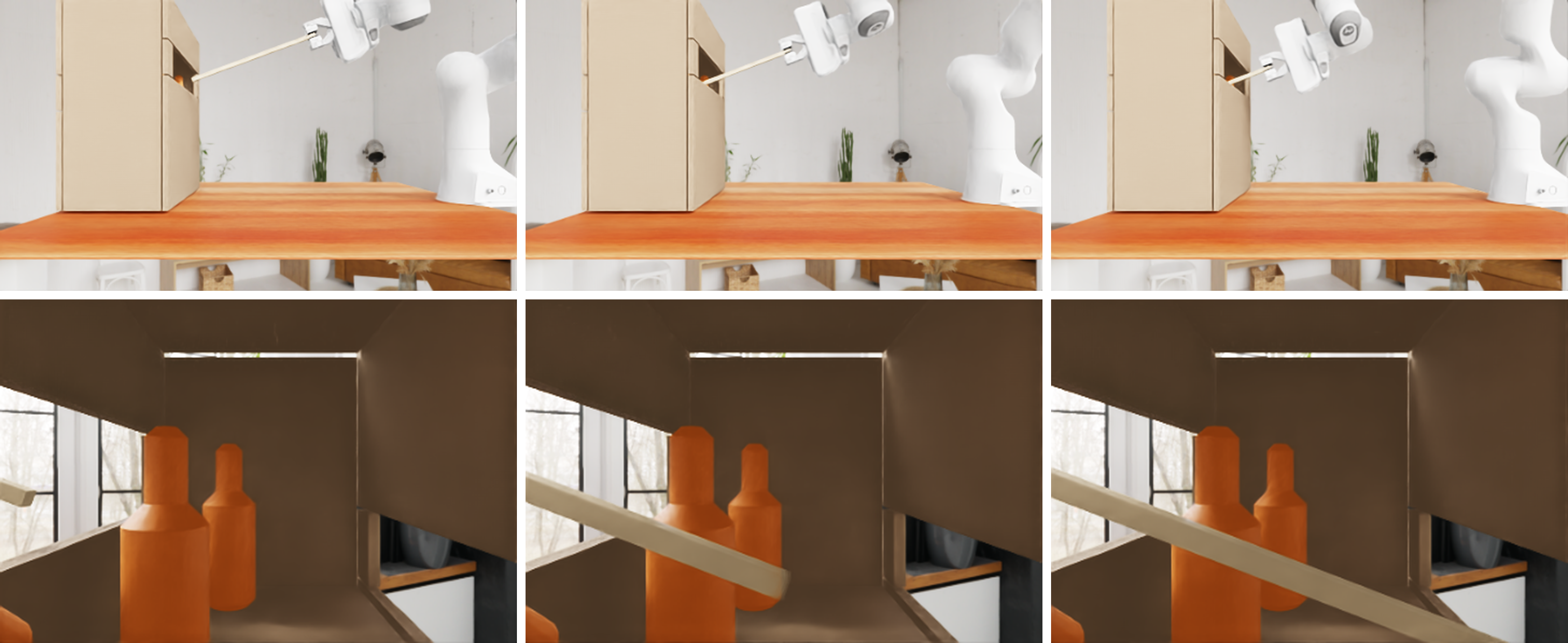}
        \caption{\texttt{Penetrate Box}}
        \label{fig:penetrate_box}
    \end{subfigure}\hfill
    \begin{subfigure}[t]{0.495\linewidth}
        \centering
        \includegraphics[width=\linewidth]{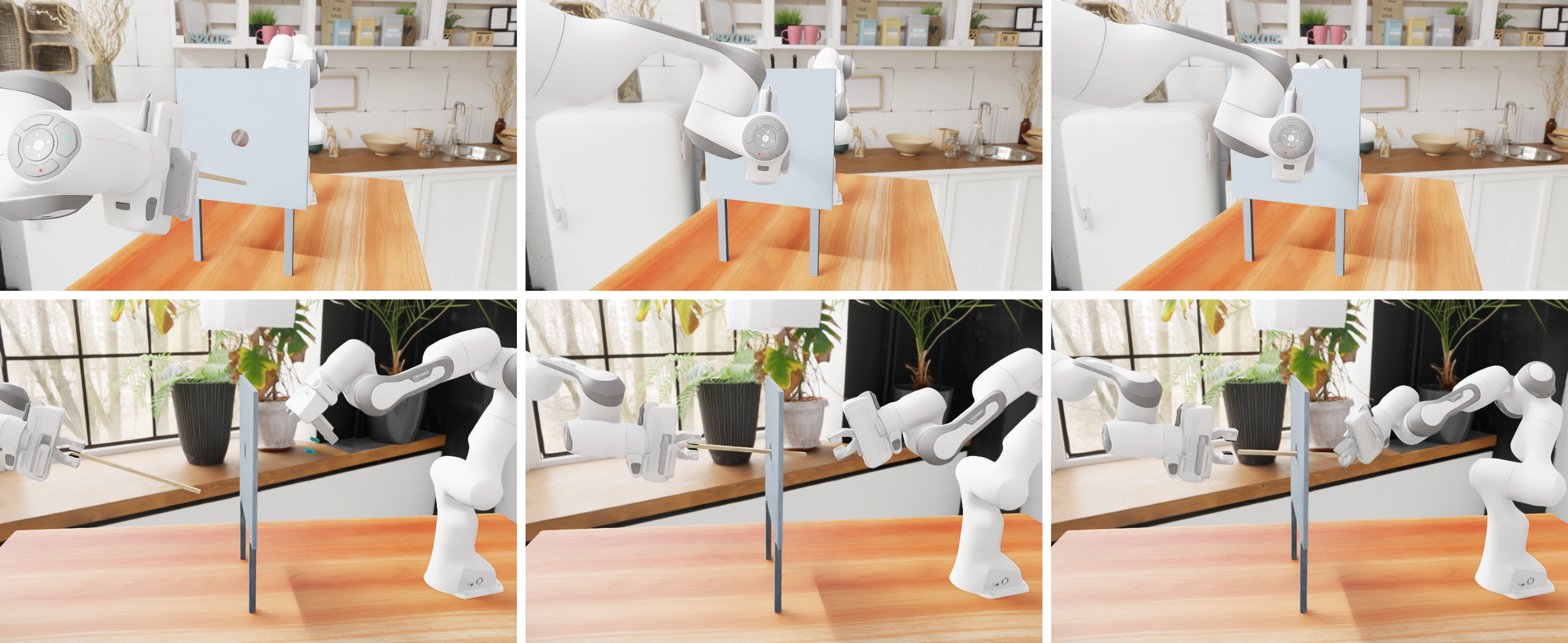}
        \caption{\texttt{Occluded Handover}}
        \label{fig:occluded_handover}
    \end{subfigure}
    \caption{\textbf{Reactive tasks.} Start, middle and end of one successful rollout of each task (left to right). \textbf{Top:} the camera view given to the agent. \textbf{Bottom:} a view shown for illustration only and never given to the agent, from a camera inside the box in (a) and from a camera beside the wall in (b).}
    \label{fig:reactive_tasks}
\vspace{-1.2\baselineskip}
\end{figure}

\subsection{Reactive Tasks}
\label{sec:exp_live}

A common concern with VLM agents is the long reasoning time. Like most simulation-based evaluations of VLM agents~\citep{liu2026roboicl,yang2026gpt,si2026fewer,zhang2026unexpected}, our main evaluation does not penalize this latency, since the simulation is paused during every query. We therefore ask whether a CaP agent with \sname{} can react to touch within its code on tasks where waiting for the next query is detrimental.

\paragraph{Tasks.}
We introduce two tasks, \texttt{Penetrate Box} and \texttt{Occluded Handover}. Unlike in our main evaluation, the simulation continues running while the VLM is queried. In both tasks, the robot starts by holding one end of a 35\,cm stick.
In \texttt{Penetrate Box}, the robot must thread the stick through a closed box. The stick enters through a slot in the front panel and exits through a slot in the back panel (\cref{fig:penetrate_box}). Three fragile bottles stand inside the box, and one of them always blocks the direct path. The only camera views the box from outside, so the agent can detect a bottle only by feeling the contact through the stick. An episode fails as soon as any bottle tilts by more than $10^\circ$ or moves by more than 20\,mm.
In \texttt{Occluded Handover}, the robot must hand the stick to a scripted partner arm behind a wall (\cref{fig:occluded_handover}). The robot pushes the stick through a hole in the wall, and after a random delay the partner grabs the far end and begins to pull. The wall hides most of the partner arm and the far end of the stick from the camera, so the agent must rely on touch to decide when to release. An episode fails if the robot releases the stick before the partner grabs it, or if the pull force exceeds 20\,N or the stick slides more than 10\,mm through its gripper before release.

\paragraph{Setup.}
We run PyRUA-Lean with GPT-6 Astra at extra-high reasoning effort. We evaluate all three observation settings on 20 seeds. Each seed randomizes the bottle layout in \texttt{Penetrate Box}, and the hole position and the partner's grasp delay in \texttt{Occluded Handover}. All settings receive the same task description, which states that the simulation continues running while the VLM is queried. We retrain the per-pad and rotation heads with additional data collected while holding the stick. Further details on the task setup are given in Supp.~\ref{sec:supp_reactive}.

\paragraph{Results.}
\begin{wraptable}{r}{0.48\textwidth}
\vspace{-0.1\baselineskip}
    \centering
    \small
    \setlength{\tabcolsep}{5pt}
    \caption{\textbf{\texttt{Penetrate Box} and \texttt{Occluded Handover} with a live simulation.} PyRUA-Lean with GPT-6 Astra on 20 episodes. The number of VLM calls, cost, and VLM time are per-episode means. \sname{} achieves the highest success rate on both tasks with the fewest VLM calls.}
    \label{tab:live}
    \begin{adjustbox}{max width=\linewidth}
    \begin{tabular}{@{}lcccc@{}}
        \toprule
        Framework (Model) & SR (\%) & Calls & Cost (\$) & Time (s) \\
        \midrule
        \multicolumn{5}{@{}l}{\texttt{Penetrate Box}} \\
        PyRUA-Lean (Astra)                 & 40 & 17.9 & 0.50 & 161 \\
        \hspace{0.6em}+ raw tactile images & 60 & 25.5 & 0.66 & 206 \\
        \rowcolor{toastfill}
        \textcolor{toastink}{\hspace{0.6em}+ \sname{} (ours)} & \textbf{95} & \textbf{8.4} & \textbf{0.47} & \textbf{148} \\
        \midrule
        \multicolumn{5}{@{}l}{\texttt{Occluded Handover}} \\
        PyRUA-Lean (Astra)                 & 45 & 19.6 & 0.86 & 212 \\
        \hspace{0.6em}+ raw tactile images & 0  & 20.6 & 0.84 & 175 \\
        \rowcolor{toastfill}
        \textcolor{toastink}{\hspace{0.6em}+ \sname{} (ours)} & \textbf{85} & \textbf{8.6} & \textbf{0.47} & \textbf{112} \\
        \bottomrule
    \end{tabular}
    \end{adjustbox}
\vspace{-1.1\baselineskip}
\end{wraptable}
As shown in \cref{tab:live}, \sname{} achieves the highest success rate on both tasks, with 95\% on \texttt{Penetrate Box} and 85\% on \texttt{Occluded Handover}. On \texttt{Penetrate Box}, every failure of the vision-only and raw-tactile settings is a bottle pushed past its limit, as the agent keeps pushing into a bottle it cannot see and does not register the contact in time. On \texttt{Occluded Handover}, the vision-only agent can only guess the release timing from the partial view of the partner arm, and succeeds in 45\% of the episodes when its guess happens to fall within the release window. The raw-tactile agent times the release from tactile images and fails in every episode, mostly because its queries are too slow to respond before the pull exceeds the limit. In contrast, the agent with \sname{} checks the tactile state within the code, and reacts without waiting for its next VLM query. It therefore issues 3.0$\times$ and 2.4$\times$ fewer VLM calls per episode than the raw-tactile setting on the two tasks, reducing the cost per episode by 29\% and 44\% and VLM time by 28\% and 36\%. These results suggest that \sname{} is well suited to dynamic and safety-critical tasks, where a single missed contact or late reaction can cause irreversible failure or damage.

\subsection{Failure Case Analysis}
\label{sec:failure_analysis}

\begin{figure*}[ht]
    \centering
    \includegraphics[width=0.85\linewidth]{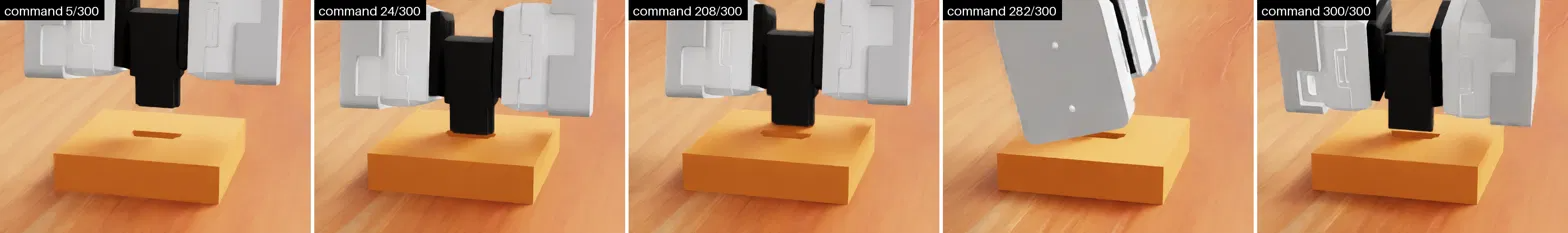}
    \caption{%
        \textbf{Failure case on Insert HDMI.}
        PyRUA-Lean with \sname{} and GPT-6 Astra, shown at five of its 300 motion commands.
        The plug lands on the socket rim just off center, and the agent searches sideways without converging, drifts away from the socket, and finally flips the correctly oriented plug.
        The tactile state stays accurate throughout, so the failure stems from the search strategy of the agent.%
    }
    \label{fig:failure_rollout}
\vspace{-1.1\baselineskip}
\end{figure*}

\Cref{fig:failure_rollout} shows a representative failure of PyRUA-Lean with ToaSt on \texttt{insert\_HDMI}. After leveling the plug with ToaSt's rotation estimate, the agent lands it on the socket rim $1.7$\,mm off-center, just outside the required $\pm0.7$\,mm window. ToaSt reports the contact correctly, but the agent's sideways search brackets the opening without ever testing its center, then drifts up to $11$\,mm away. With its budget nearly spent, it flips the plug by $180^\circ$ even though the plug was correctly oriented. ToaSt's rotation error stayed below $0.3^\circ$ throughout, so the failure lies in the agent's search rather than in perception. This pattern is typical. We check all 61 failed episodes of PyRUA-Lean with \sname{} in our main evaluation against simulator ground truth. Of these, 53 stem from the agent's strategy, the command budget, or the grasp, and only 8 from an erroneous \sname{} reading. We provide the detailed analysis of failure modes in Supp.~\ref{sec:supp_results}.
\section{Conclusion}
\label{sec:conclusion}

We present \sname{}, which represents touch for VLM agents as a compact physical state produced by a trained tactile interpreter. \sname{} integrates into both direct-action and Code-as-Policies (CaP) agents, improving the success rate over raw tactile images at lower cost on the UniVTAC and OpenViTac benchmarks. It also lets a CaP agent react to touch within its own code, substantially raising its success rate on two reactive tasks while reducing both cost and VLM time. Finally, we evaluate the interpreter on three unseen objects differing in size, texture, or geometry, showing its generalization across all three without additional head retraining. Since \sname{} changes only how tactile information reaches the agent, several complementary directions remain open. While we evaluate \sname{} with closed-weight frontier VLMs to match prior tactile agents, adopting open-weight VLMs~\citep{pikus2026pretraining,fu2026cap} could further reduce cost. Extending the queryable state to other modalities such as wrist force/torque could also provide a unified sensing interface for robot agents. We hope \sname{} encourages further research on how robot agents can sense and act on touch.

\clearpage
\bibliographystyle{plainnat}
\bibliography{main}

\clearpage
\appendix{\setlength{\intextsep}{8pt plus 2pt minus 2pt}   

\providecolor{toastfill}{HTML}{FDEBD3}
\providecolor{toastink}{HTML}{C2410C}
\newcommand{\zz}{\textcolor{black!35}{0}}           

\section{Tactile Interpreter Details}
\label{sec:supp_interpreter}

\paragraph{Inputs and architecture.}
The frozen encoder~\citep{chen2026univtac} maps the tactile image of each pad to a 512-d feature $\mathbf{f}$. Each head receives $\mathbf{f}$ and its differences from up to three reference features of the same pad, extracted from the no-contact image at the start of the episode ($\mathbf{f}^{\text{rest}}$), from the first frame of the current contact ($\mathbf{f}^{\text{ref}}$), and from the previous tactile reading ($\mathbf{f}^{\text{prev}}$). All heads also receive the gripper opening $w$. The rotation head additionally receives a one-hot code of the held object, and the slip head the change in gripper opening and the number of commands between the two readings.~\Cref{tab:interpreter_heads} lists the inputs and outputs of each head, and~\cref{tab:supp_interpreter_arch} their architecture. Each head is an MLP with GELU activations~\citep{hendrycks2016gaussian} and dropout after the first layer. The accuracy of the trained heads on held-out seeds is reported in~\cref{tab:supp_heldout} of Supp.~\ref{sec:supp_data}.

\newcolumntype{Y}{>{\raggedright\arraybackslash}X}
\begin{table*}[!htbp]
  \centering
  \small
  \setlength{\tabcolsep}{5pt}
  \caption{\textbf{Heads of the tactile interpreter.} All heads share the frozen UniVTAC encoder features $\mathbf{f}$ of each pad. Stiffness and roughness are reported only when both pads are in contact and the feature of each pad differs from its rest feature by more than a fixed threshold. The last column gives the field names of \texttt{robo.touch()}.}
  \label{tab:interpreter_heads}
  \begin{tabularx}{\textwidth}{@{}lYYY@{}}
    \toprule
    Head      & Input & Output & \texttt{touch()} field \\
    \midrule
    Contact   & $[\mathbf{f},\, \mathbf{f}-\mathbf{f}^{\text{rest}}]$ & Contact flag per pad & \texttt{left/right.contact} \\
    Per-pad   & $[\mathbf{f},\, \mathbf{f}-\mathbf{f}^{\text{rest}},\, \mathbf{f}-\mathbf{f}^{\text{ref}}]$ & Indentation, contact centroid, and 3D shear per pad (mm) & \texttt{indentation}, \texttt{centroid\_eef}, \texttt{shear\_eef} \\
    Rotation  & $[\mathbf{f},\, \mathbf{f}-\mathbf{f}^{\text{rest}}]$, object one-hot & In-hand orientation (deg) & \texttt{inhand\_rot\_eef} \\
    Slip      & $[\mathbf{f}-\mathbf{f}^{\text{prev}},\, \mathbf{f}-\mathbf{f}^{\text{rest}}]$, $\Delta w$, $\log(1+n)$ for $n$ commands & Slip flag & \texttt{slip} \\
    Stiffness & As per-pad & Young's modulus ($\log_{10}$ MPa) & \texttt{stiffness\_mpa} \\
    Roughness & As per-pad & Surface bump height (mm) & \texttt{roughness\_mm} \\
    \bottomrule
  \end{tabularx}
\end{table*}

\begin{table}[!htbp]
  \centering
  \small
  \setlength{\tabcolsep}{4pt}
  \caption{\textbf{Architecture of the interpreter heads.} Hidden layers are given as depth $\times$ width. The frozen ResNet-18~\citep{he2016deep} encoder produces a 512-d feature for each pad.}
  \label{tab:supp_interpreter_arch}
  \begin{tabular}{@{}lcrrr@{}}
    \toprule
    Head      & Hidden layers   & In dim. & Out dim. & Parameters \\
    \midrule
    Contact   & $3 \times 2048$ & 2049    & 2        & 12{,}595{,}202 \\
    Per-pad   & $3 \times 2048$ & 3073    & 14       & 14{,}716{,}942 \\
    Rotation  & $3 \times 2048$ & 2061    & 9        & 12{,}634{,}121 \\
    Slip      & $2 \times 256$  & 2051    & 1        & 591{,}361 \\
    Stiffness & $3 \times 1024$ & 3073    & 1        & 5{,}248{,}001 \\
    Roughness & $3 \times 1024$ & 3073    & 1        & 5{,}248{,}001 \\
    \midrule
    \multicolumn{4}{@{}l}{Trained heads (total)}    & 51{,}033{,}628 \\
    \multicolumn{4}{@{}l}{Frozen ResNet-18 encoder} & 11{,}439{,}168 \\
    \bottomrule
  \end{tabular}
\end{table}

\paragraph{Rotation head.}
The two pads cannot distinguish a grasp from the same grasp turned by $180^\circ$ about the closing axis of the gripper. The head is therefore trained to predict a 9-D target that does not change under this flip: $r_y$ and the upper-triangular entries of $r_x r_x^{\top}$, where $r_x$ and $r_y$ are the first two rows of the rotation $R$ from the object frame to the end-effector frame. This target builds on the continuous two-row rotation representation~\citep{zhou2019continuity}.

\sname{} resolves the remaining flip by taking the candidate closer to a default orientation at the first frame of a contact and the candidate closer to the previous reading afterwards. For objects that are symmetric about an axis, rotation about that axis is removed.

\clearpage
\section{Interpreter Training Data}
\label{sec:supp_data}

\paragraph{Sources.}
\Cref{tab:supp_data_sources} lists the episodes each head is trained on. The \emph{UniVTAC benchmark} recordings are rollouts of five UniVTAC tasks by our scripted controllers and the released experts, and the \emph{OpenViTac expert} recordings are rollouts of the released OpenViTac experts. The two \emph{playgrounds} place the objects of each benchmark in the gripper and vary the grasp pose, the grip strength, and the arm motion. The OpenViTac playground also includes the property blocks, different squeeze strengths of the hardness blocks, and motions of the gripper. Finally, the \emph{property sweeps} vary the stiffness of the hardness block, the bump height of the rough block, and the density of a rigid block.

\begin{table*}[!htbp]
  \centering
  \small
  \caption{\textbf{Training data of each interpreter head.} Number of episodes loaded from each source and the size of the resulting training set. A check mark denotes that the head uses the part of the source that carries its label. The stiffness head trains on 815 expert, 155 property-block, 78 squeeze and 300 sweep episodes. The roughness head trains on a subset of these.}
  \label{tab:supp_data_sources}
  \setlength{\tabcolsep}{7pt}
  \begin{tabular}{@{}l cc ccc r@{}}
    \toprule
    & \multicolumn{2}{c}{UniVTAC} & \multicolumn{3}{c}{OpenViTac} & \\
    \cmidrule(lr){2-3}\cmidrule(lr){4-6}
    Head & Benchmark & Playground & Expert & Playground & Sweeps & Training set \\
    \midrule
    Contact   & 920 & 464 & 842 & 772 & --  & 612k frames \\
    Per-pad   & 920 & 464 & 842 & 772 & --  & 609k frames \\
    Slip      & 759 & 464 & 823 & 576 & --  & 1.40M frame pairs \\
    Rotation  & 819 & 464 & 750 & 178 & --  & 366k frames \\
    Stiffness & --  & --  & \cmark & \cmark & 300 & 84k frames \\
    Roughness & --  & --  & \cmark & \cmark & 100 & 46k frames \\
    \bottomrule
  \end{tabular}
\end{table*}

\paragraph{Labels and training.}
\Cref{tab:supp_head_training} lists the training settings of each head, and all labels are calculated from the simulator. All six heads are trained on a single NVIDIA RTX A6000.

\paragraph{Accuracy on held-out seeds.}
\Cref{tab:supp_heldout} reports the accuracy of the contact, per-pad, rotation, and slip heads on the held-out seeds.

\begin{table}[!htbp]
  \begin{minipage}[t]{0.48\linewidth}
      \centering
  \small
  \setlength{\tabcolsep}{5pt}
  \caption{\textbf{Training of the interpreter heads.} All heads use AdamW~\citep{loshchilov2017decoupled} with a learning rate and weight decay of $10^{-3}$, with a cosine schedule~\citep{loshchilov2016sgdr} except for slip, which uses a constant learning rate. $^\dagger$Centroid and shear are masked on frames without contact.}
  \label{tab:supp_head_training}
  \begin{tabular}{@{}llrrr@{}}
    \toprule
    Head      & Loss          & Batch & Epochs & Steps \\
    \midrule
    Contact   & MSE           & 1024  & 60     & 35{,}820 \\
    Per-pad   & MSE$^\dagger$ & 1024  & 60     & 35{,}700 \\
    Rotation  & MSE           & 1024  & 60     & 21{,}420 \\
    Slip      & BCE           & 1024  & 40     & 54{,}600 \\
    Stiffness & MSE           & 512   & 60     & 9{,}780 \\
    Roughness & MSE           & 512   & 60     & 5{,}340 \\
    \bottomrule
  \end{tabular}

  \end{minipage}\hfill
  \begin{minipage}[t]{0.48\linewidth}
      \centering
  \small
  \setlength{\tabcolsep}{3pt}
  \caption{\textbf{Accuracy of the interpreter heads.} Accuracy on the held-out 20\% of seeds of each group of recordings. Contact accuracy is computed per pad and frame. Rotation errors are given as the range of per-object values within each group.}
  \label{tab:supp_heldout}
  \begin{adjustbox}{max width=\linewidth}
  \begin{tabular}{@{}lcccc@{}}
    \toprule
                                & \multicolumn{2}{c}{UniVTAC} & \multicolumn{2}{c}{OpenViTac} \\
    \cmidrule(lr){2-3}\cmidrule(l){4-5}
                                & Bench.     & Play.       & Expert      & Play. \\
    \midrule
    \multicolumn{5}{@{}l}{\textit{Contact} (\%)} \\
    \hspace{0.6em}Accuracy $\uparrow$ & 99.1 & 94.8      & 93.3        & 95.4 \\
    \midrule
    \multicolumn{5}{@{}l}{\textit{Per-pad}, MAE (mm) $\downarrow$} \\
    \hspace{0.6em}Indentation   & 0.050      & 0.055       & 0.084       & 0.081 \\
    \hspace{0.6em}Centroid      & 0.18       & 0.21        & 0.33        & 0.62 \\
    \hspace{0.6em}Shear         & 0.036      & 0.019       & 0.110       & 0.057 \\
    \midrule
    \multicolumn{5}{@{}l}{\textit{Rotation}, per-object range ($^\circ$) $\downarrow$} \\
    \hspace{0.6em}Median        & 0.19--0.52 & 0.35--3.69  & 0.16--0.65  & 1.23--4.09 \\
    \midrule
    \multicolumn{5}{@{}l}{\textit{Slip} (\%)} \\
    \hspace{0.6em}False pos. $\downarrow$ & 2.4   & 4.1   & 1.4   & 2.5 \\
    \hspace{0.6em}Recall $\uparrow$  & 88.0  & 76.8  & 54.8  & 52.0 \\
    \bottomrule
  \end{tabular}
  \end{adjustbox}
  \end{minipage}
\end{table}

\paragraph{Training data ablation.}
For the ablation in \cref{sec:exp_ablation}, the \emph{task recordings} are the UniVTAC benchmark and OpenViTac expert recordings, and the \emph{playground data} is the remaining training data. The playground data accounts for 546K of the 767K frames (71\%). Each head is retrained on one part with the same settings. The heads trained on task recordings fail on contact conditions that are missing from these recordings.

\clearpage
\section{The Tactile State Interface}
\label{sec:supp_method}

\paragraph{Fields of the tactile state.}
\Cref{tab:supp_fields} lists the fields of the tactile state. Contact, indentation, shear, and contact centroid are reported for each pad, whereas in-hand rotation, slip, stiffness, and roughness are single values for the whole grasp. The agent can also compare two readings, which returns the change in each quantity and lets it detect events such as a sudden change in shear.

\begin{table*}[!htbp]
  \centering
  \small
  \setlength{\tabcolsep}{5pt}
  \caption{\textbf{Fields of the tactile state.} Each physical quantity is exposed as a current reading and, where applicable, as its change between two readings, which is returned by \texttt{TouchState.delta()}. Vectors are expressed in the end-effector frame.}
  \label{tab:supp_fields}
  \begin{adjustbox}{max width=\linewidth}
  \begin{tabular}{@{} l l l l l @{}}
    \toprule
    & \multicolumn{2}{c}{Current reading} & \multicolumn{2}{c}{Change between readings} \\
    \cmidrule(lr){2-3} \cmidrule(l){4-5}
    Quantity & Field & Content & Field & Content \\
    \midrule
    Contact     & \texttt{contact}          & Flag per pad           & \texttt{contact\_gained}            & Pad gained contact \\
                &                           &                        & \texttt{contact\_lost}              & Pad lost contact \\
    \addlinespace
    Indentation & \texttt{indentation}      & Depth per pad (mm)     & \texttt{indentation}                & Change per pad \\
    \addlinespace
    Shear       & \texttt{shear\_eef}       & Vector per pad (mm)    & \texttt{shear}                      & Change vector per pad \\
                &                           &                        & \texttt{shear\_mm}                  & Magnitude of the change \\
    \addlinespace
    Centroid    & \texttt{centroid\_eef}    & Position per pad (mm)  & \texttt{centroid}                   & Change vector per pad \\
                &                           &                        & \texttt{centroid\_mm}               & Magnitude of the change \\
    \addlinespace
    Rotation    & \texttt{inhand\_rot\_eef}             & Rotation vector (deg)        & \texttt{inhand\_rot}      & Change vector \\
                & \texttt{inhand\_rot\_undefined\_axis} & Axis with undefined rotation & \texttt{inhand\_rot\_deg} & Magnitude of the change \\
    \addlinespace
    Onset       & \texttt{onset\_index}     & Number of contact onsets so far & -- & -- \\
    Slip        & \texttt{slip}             & Flag                   & -- & -- \\
    Stiffness   & \texttt{stiffness\_mpa}   & Young's modulus (MPa)  & -- & -- \\
    Roughness   & \texttt{roughness\_mm}    & Bump height (mm)       & -- & -- \\
    \bottomrule
  \end{tabular}
  \end{adjustbox}
\end{table*}

\paragraph{Primitives.}
\texttt{robo.touch()} returns the current tactile state without spending simulation time or motion commands, so the agent can call it inside its own control loops. In addition, \texttt{move\_to}, \texttt{move\_delta}, and \texttt{set\_gripper} accept an optional \texttt{until} condition on the tactile state, which is checked before the first command and after every command and stops the motion as soon as it is true. \Cref{fig:touch_univtac} shows the documentation of \texttt{robo.touch()} on UniVTAC, copied exactly from the prompts of the final runs. On OpenViTac, it additionally documents the stiffness and roughness fields and reports typical readings measured on that benchmark.

\begin{figure*}[!htbp]
\begin{lstlisting}[basicstyle=\ttfamily\fontsize{6.5}{7.5}\selectfont, columns=fullflexible, keepspaces=true,
  breaklines=true, breakindent=0pt, frame=single, framesep=4pt,
  upquote=false]
robo.touch(frame: str, obj: str | None = None)
    What the two fingertip pads feel now, as numbers. Free: no time passes and no commands are spent.
    ``frame`` ("eef" or "base", required) is the frame of every vector in the result; field names keep their
    ``_eef`` suffix either way. ``obj`` names the object you are holding, one of this task's touch objects
    (listed after this reference); it is remembered, so later readings, including those taken during guarded
    motions, use it until you name another. ``inhand_rot_eef`` and ``inhand_rot_undefined_axis`` are None until
    you name the object; the pad readings are reported either way. The rotation is read as the object you name.
    Returns a TouchState:

    - ``left`` / ``right`` (FingerTouch), one per pad:
      ``contact``: the gel is pressed in by more than 0.1 mm over a small area.
      ``indentation`` (mm): how deep the gel is pressed in at its deepest point, a proxy for the normal force;
      0 without contact; readings stop at 3.0.
      ``centroid_eef`` ((x, y, z) mm): centre of the pressed area; with "eef", relative to the TCP (within about
      5 mm along EEF x, 2.5-16 mm towards the wrist along EEF z); with "base", its absolute position. None
      without contact.
      ``shear_eef`` ((x, y, z) mm): mean sideways displacement of the gel, i.e. the tangential load on the pad;
      when the object resists the gripper's motion, it points opposite to the motion. None without contact.
    - ``inhand_rot_eef`` (rotation vector, deg): how the held object sits in the hand, from one fixed zero: the
      object in its default (unrotated) orientation with the gripper pointing straight down, e.g. (0, 7, 0) =
      turned 7 deg about EEF +y from that. This task's usual grasp reads close to (0, 0, 0); a different grasp
      reads how far it is turned from it (e.g. held across its other faces: about 90 deg). The pads cannot
      tell a 180-deg turn about EEF y (the closing axis), so at onset the reading is the nearer of the two to
      zero. It includes any tilt the object already had when first grasped, is measured at contact onset and
      followed continuously after it (it does not wrap, even through a quarter turn). Onset is the
      first contact after an empty hand (for an object held at the start, your first reading); None without
      contact. It restarts after two readings in a row without contact, or when the gripper opens more than 2 mm
      wider than at onset. For an object symmetric about an axis, rotation about that axis is removed;
      ``inhand_rot_undefined_axis`` gives the axis.
    - ``slip``: the held object moved more than 0.5 mm along the pads or 1 deg since the previous reading; None
      when this sensor cannot judge it (some sensors only judge readings at most 8 commands apart, as during a
      guarded motion).
    - ``onset_index``: contact onsets so far (equal values = same grasp); None without contact.

    Typical readings in this setup (for scale, not as targets):

      state                         indentation                  shear length
      light contact (just touching) 0.1-0.5 mm                   about 0.1 mm
      firm grasp, nothing pushing   0.7-1.4 mm (often 1.2-1.4)   0.05-0.7 mm (median 0.17)
      pressed in deeper             3.0 mm (the ceiling)

    Pushing a held object against something or sideways changes shear by 0.25-1.4 mm (largest tenth 1.6-5),
    centroid by 0.9-2.3 mm (3-7) and indentation by 0.1 mm (0.7-0.9). Noise between consecutive readings of an
    unchanged contact: up to about 0.03 mm indentation, 0.05 mm shear, 0.1 mm centroid, 0.3 deg rotation (1 deg
    while the object turns quickly).

    Compare with a baseline, not absolute values: resting values differ from grasp to grasp, so a fixed
    threshold fires early on one grasp and never on another. Take ``t0 = robo.touch("eef")`` when a phase starts
    and test ``robo.touch("eef").delta(t0)``; treat a change as real when it is several times the noise and
    persists over consecutive readings.

    Guarded motions: ``move_to``, ``move_delta`` and ``set_gripper`` take ``until``, a function of a TouchState
    (frame "eef") that returns True to stop. It is checked before the first command and after every command;
    the motion stops at the first True. The result then has ``stopped`` (whether ``until`` fired) and ``touch``
    (the last reading). One guarded call may plan at most 200 commands (one per step, or per 1 mm of finger
    travel), else ValueError and nothing moves. If ``until`` raises, the motion stops and the exception
    propagates.
\end{lstlisting}
\caption{Documentation of \texttt{robo.touch()} shown to the CaP agent with \sname{} on UniVTAC.}
\label{fig:touch_univtac}
\end{figure*}

\paragraph{Prompt adaptation.}
\Cref{tab:prompt_changes} summarizes how the prompt of each setting differs from the original framework. For TacTalent~\citep{yang2026gpt}, \sname{} replaces the tactile images in both the observations and the demonstrations with the tactile state and adds a legend that defines its fields. PyRUA-Lean~\citep{si2026fewer} has no setting for these benchmarks, so we port it from its RoboDojo~\citep{chen2026robodojo} setting and give it the task description of TacTalent and one tip per task. The vision-only, raw-tactile, and \sname{} settings all share this port and differ only in the tactile description.

\begin{table}[!htbp]
  \centering
  \small
  \setlength{\tabcolsep}{4pt}
  \caption{\textbf{Prompt adaptation for each framework and setting.} The adaptations are the same on UniVTAC and OpenViTac.}
  \label{tab:prompt_changes}
  \begin{tabularx}{\columnwidth}{@{}l>{\raggedright\arraybackslash}X@{}}
    \toprule
    Framework & Change relative to the original prompt \\
    \midrule
    TacTalent & None \\
    \hspace{0.6em}+ raw tactile images & None \\
    \rowcolor{toastfill}
    \textcolor{toastink}{\hspace{0.6em}+ \sname{} (ours)} & Tactile images replaced by the tactile state in every observation and demonstration, with a legend of its fields. \\
    \midrule
    PyRUA-Lean & Ported to a Franka Panda~\citep{haddadin2024franka} with a parallel gripper. \\
        \hspace{0.6em}+ raw tactile images & Tactile images of both pads available through \texttt{robo.show()}, with guidance on reading them. \\
    \rowcolor{toastfill}
    \textcolor{toastink}{\hspace{0.6em}+ \sname{} (ours)} & \texttt{robo.touch()} and the \texttt{until} argument, with guidance on using the tactile state. \\
    \bottomrule
  \end{tabularx}
\end{table}

\clearpage
\section{Evaluation Details}
\label{sec:supp_eval}

\paragraph{Tasks.}\label{sec:supp_tasks}
We exclude \texttt{grasp\_classify} of UniVTAC, which TacTalent solves in all of its published episodes with vision alone~\citep{yang2026gpt}. We also exclude the two weight tasks of OpenViTac, \texttt{weight\_classify} and \texttt{can\_empty\_select}, whose weight difference is not visible in the tactile images. In the published records of TacTalent, tactile images even lower the success rate on both tasks, from 50\% to 40\% and from 70\% to 50\%.

\paragraph{Seeds and episodes.}
Every setting is evaluated on 20 episodes per task except for \texttt{insert\_block\_v2}, where we run 20 per block shape for a total of 60 episodes. In total, each setting is evaluated on 140 episodes on UniVTAC and 220 on OpenViTac. The first 10 episodes of each task use the evaluation seeds of TacTalent, and all evaluation seeds are disjoint from those used to train the interpreter. Claude Fable 5.2 is evaluated on a subset of these episodes. For each task, it uses the 10 TacTalent seeds and 4 further seeds, and for \texttt{insert\_block\_v2}, 12 per block shape. In total, this subset contains 98 episodes on UniVTAC and 148 on OpenViTac.

\paragraph{TacTalent baselines.}
For the vision-only and raw-tactile settings of TacTalent, we reuse its published episode records on the TacTalent seeds, which cover 69 UniVTAC and 110 OpenViTac episodes per setting, and run the remaining 181 episodes ourselves. The published records contain token counts but no cost or timing, so we compute their cost from the token counts and report the VLM time of TacTalent over the 181 episodes that we run ourselves. On four tasks, the published runs used a command budget that differs from ours: 300 on \texttt{pull\_out\_key} and 600 on \texttt{insert\_HDMI} for raw-tactile, and 200 on \texttt{insert\_block\_v1} and 100 on \texttt{hardness\_classify} for vision-only. TacTalent does not release its OpenViTac demonstrations, so we re-collect them by running its released collection script without modification on the seeds of the published demonstrations. 

\paragraph{Sensor configuration.}
OpenViTac~\citep{wu2026openvitac} simulates the same GelSight Mini~\citep{yuan2017gelsight} as UniVTAC~\citep{chen2026univtac}, but its default Taxim~\citep{si2022taxim} backend swaps the red and blue channels of the gel background. We therefore port the sensor configuration of UniVTAC by rendering with the same Taxim backend of TacEx~\citep{nguyen2024tacex} as UniVTAC and TacTalent, which brings the rest images of OpenViTac within the variation of UniVTAC.

\paragraph{Run settings.}
Each PyRUA-Lean episode allows up to 40 code cells and 300\,s of wall-clock time per cell, within a per-task budget of 200 to 600 motion commands executed at 60 commands per simulated second. TacTalent requests chunks of 5 or 10 end-effector actions and runs under the same per-task command budget. Both agents use GPT-6 Astra~\citep{openai2026gpt6astra} with reasoning effort \emph{xhigh}, and we additionally use Fable 5.2~\citep{anthropic2026fable52} with reasoning effort \emph{low} for PyRUA-Lean.

\clearpage
\section{Additional Results}
\label{sec:supp_results}

\paragraph{Per-task success rates.}
\Cref{tab:supp_per_task} reports the success rate on each task. For PyRUA-Lean with GPT-6 Astra, \sname{} matches or improves over raw tactile images on 14 of the 16 tasks. With Fable 5.2, PyRUA-Lean with \sname{} succeeds in every episode on 14 of the 16 tasks. For TacTalent, the \sname{} and raw-tactile settings are within one or two episodes of each other on most tasks.

\begin{table*}[!thbp]
  \centering
  \small
  \caption{\textbf{Per-task success rate.} Success rate (\%) over 20 episodes per task for GPT-6 Astra and 14 episodes per task for Fable 5.2, on (a) UniVTAC and (b) OpenViTac simulation benchmarks. \texttt{insert\_block\_v2} pools its three block shapes and uses 60 and 36 episodes, respectively. The average pools all episodes, so \texttt{insert\_block\_v2} counts three times.}
  \label{tab:supp_per_task}
  \setlength{\tabcolsep}{4.2pt}
  \begin{subtable}{\textwidth}
    \centering
    \caption{UniVTAC}
    \label{tab:supp_per_task_univtac}
    \setlength{\tabcolsep}{14.2pt}
    \begin{adjustbox}{max width=\linewidth}
    \begin{tabular}{@{}lcccccccc@{}}
    \toprule
    Framework (Model) & \makecell{Insert\\HDMI} & \makecell{Insert\\hole} & \makecell{Insert\\tube} & \makecell{Lift\\bottle} & \makecell{Lift\\can} & \makecell{Pull out\\key} & \makecell{Put bottle\\in shelf} & \makecell{\textit{Avg.}} \\
    \midrule
    PyRUA-Lean (Astra) & 45.0 & 65.0 & 100.0 & 70.0 & 10.0 & 25.0 & 55.0 & 52.9 \\
    \hspace{0.6em}+ raw tactile images & 55.0 & 65.0 & 100.0 & 100.0 & 95.0 & 100.0 & 40.0 & 79.3 \\
    \rowcolor{toastfill}
    \textcolor{toastink}{\hspace{0.6em}+ \sname{} (ours)} & 75.0 & 100.0 & 100.0 & 100.0 & 100.0 & 100.0 & 60.0 & \textbf{90.7} \\
    \midrule
    PyRUA-Lean (Fable) & 64.3 & 71.4 & 92.9 & 64.3 & 42.9 & 14.3 & 71.4 & 60.2 \\
    \hspace{0.6em}+ raw tactile images & 78.6 & 100.0 & 92.9 & 100.0 & 42.9 & 100.0 & 92.9 & 86.7 \\
    \rowcolor{toastfill}
    \textcolor{toastink}{\hspace{0.6em}+ \sname{} (ours)} & 100.0 & 100.0 & 100.0 & 100.0 & 100.0 & 100.0 & 100.0 & \textbf{100.0} \\
    \midrule
    TacTalent (Astra) & 45.0 & 45.0 & 95.0 & 100.0 & 85.0 & 30.0 & 95.0 & 70.7 \\
    \hspace{0.6em}+ raw tactile images & 85.0 & 95.0 & 95.0 & 100.0 & 100.0 & 85.0 & 95.0 & 93.6 \\
    \rowcolor{toastfill}
    \textcolor{toastink}{\hspace{0.6em}+ \sname{} (ours)} & 95.0 & 100.0 & 100.0 & 90.0 & 85.0 & 95.0 & 100.0 & \textbf{95.0} \\
    \bottomrule
    \end{tabular}
    \end{adjustbox}
  \end{subtable}
  \par\vspace{0.8em}
  \begin{subtable}{\textwidth}
    \centering
    \caption{OpenViTac}
    \label{tab:supp_per_task_openvitac}
    \setlength{\tabcolsep}{4.85pt}
    \begin{adjustbox}{max width=\linewidth}
    \begin{tabular}{@{}lcccccccccc@{}}
    \toprule
    Framework (Model) & \makecell{Grasp\\fragile chip} & \makecell{Hardness\\classify} & \makecell{Insert\\USB} & \makecell{Insert\\block (v1)} & \makecell{Insert\\block (v2)} & \makecell{Pull\\drawer} & \makecell{Roughness\\classify} & \makecell{Roughness\\regrasp} & \makecell{Turn\\gear pair} & \makecell{\textit{Avg.}} \\
    \midrule
    PyRUA-Lean (Astra) & 55.0 & 75.0 & 35.0 & 40.0 & 48.3 & 85.0 & 85.0 & 80.0 & 40.0 & 58.2 \\
    \hspace{0.6em}+ raw tactile images & 80.0 & 85.0 & 50.0 & 40.0 & 61.7 & 100.0 & 85.0 & 95.0 & 50.0 & 70.0 \\
    \rowcolor{toastfill}
    \textcolor{toastink}{\hspace{0.6em}+ \sname{} (ours)} & 90.0 & 95.0 & 35.0 & 95.0 & 83.3 & 100.0 & 95.0 & 100.0 & 40.0 & \textbf{81.8} \\
    \midrule
    PyRUA-Lean (Fable) & 71.4 & 71.4 & 50.0 & 21.4 & 50.0 & 71.4 & 64.3 & 78.6 & 42.9 & 56.8 \\
    \hspace{0.6em}+ raw tactile images & 85.7 & 92.9 & 78.6 & 28.6 & 52.8 & 100.0 & 85.7 & 100.0 & 71.4 & 73.6 \\
    \rowcolor{toastfill}
    \textcolor{toastink}{\hspace{0.6em}+ \sname{} (ours)} & 100.0 & 100.0 & 92.9 & 100.0 & 100.0 & 100.0 & 100.0 & 100.0 & 50.0 & \textbf{94.6} \\
    \midrule
    TacTalent (Astra) & 95.0 & 70.0 & 90.0 & 55.0 & 56.7 & 100.0 & 100.0 & 95.0 & 75.0 & 77.3 \\
    \hspace{0.6em}+ raw tactile images & 100.0 & 90.0 & 100.0 & 70.0 & 58.3 & 100.0 & 95.0 & 100.0 & 70.0 & 81.8 \\
    \rowcolor{toastfill}
    \textcolor{toastink}{\hspace{0.6em}+ \sname{} (ours)} & 100.0 & 100.0 & 85.0 & 65.0 & 66.7 & 100.0 & 95.0 & 100.0 & 70.0 & \textbf{83.2} \\
    \bottomrule
    \end{tabular}
    \end{adjustbox}
  \end{subtable}
\end{table*}

\paragraph{Failure modes.}
We review all 61 failed episodes of PyRUA-Lean with \sname{}, 53 with GPT-6 Astra and 8 with Fable 5.2. We check every reading against the ground truth of the simulator, and attribute a failure to \sname{} only when the agent acted on a reading that was wrong. Under this criterion, 8 failures are caused by an erroneous reading of \sname{}, 7 of the in-hand rotation and 1 of contact. Four of these occur on \texttt{turn\_gear\_pair}, where the rotation head misestimates the tilt of the gear by about 20$^\circ$ and the agent tilts the hand to correct it. Of the other failures, 51 are caused by the strategy of the agent, as in the example of \cref{fig:failure_rollout}, 1 by an insufficient command budget, and 1 by the grasp.

\newpage

\paragraph{Comparison with learned policies.}
All three configurations with \sname{} exceed the strongest learned baseline on both benchmarks, SimpleTouch~\citep{yang2026simpletouch} on UniVTAC and OpenVTLA~\citep{wu2026openvitac} on OpenViTac (\cref{tab:baseline_comparison}). The gap is largest on the contact-dependent insertion tasks, where no learned baseline exceeds 12\% on the two \texttt{insert\_block} tasks, while every configuration with \sname{} reaches at least 65\%. Baseline values come from the original reports and follow their own evaluation protocols, so this comparison is indicative rather than controlled.

\begin{table*}[!htbp]
  \centering
  \small
  \caption{\textbf{Comparison with VLA and WAM baselines.} Success rate (\%) on (a) UniVTAC and (b) OpenViTac. Baseline values are taken from UniVTAC~\citep{chen2026univtac}, SimpleTouch~\citep{yang2026simpletouch}, and OpenViTac~\citep{wu2026openvitac} and follow their original evaluation protocols. We keep only the tasks shared with our evaluation and recompute every average as the unweighted mean over these tasks, so our averages differ from \cref{tab:supp_per_task}.}
  \label{tab:baseline_comparison}
  \begin{subtable}{\textwidth}
    \centering
    \caption{UniVTAC}
    \label{tab:baseline_comparison_univtac}
    \setlength{\tabcolsep}{8.2pt}
    \begin{adjustbox}{max width=\linewidth}
    \begin{tabular}{@{}llcccccccc@{}}
    \toprule
    & Method & \makecell{Insert\\HDMI} & \makecell{Insert\\hole} & \makecell{Insert\\tube} & \makecell{Lift\\bottle} & \makecell{Lift\\can} & \makecell{Pull out\\key} & \makecell{Put bottle\\in shelf} & \makecell{\textit{Avg.}} \\
    \midrule
    \multirow{3}{*}{\makecell[l]{\textit{Task-specific}\\\textit{policies}}}
    & ACT~\citep{zhao2023learning} & 15.0 & 19.0 & 45.0 & 42.0 & 20.0 & 28.0 & 28.0 & 28.1 \\
    & VITaL~\citep{george2025vital} & 6.0 & 25.0 & 34.0 & 72.0 & 8.0 & 47.0 & 32.0 & 32.0 \\
    & UniVTAC-ACT~\citep{chen2026univtac} & 28.0 & 24.0 & 56.0 & 71.0 & 29.0 & 46.0 & 31.0 & 40.7 \\
    \midrule
    \textit{VLA}
    & $\pi_{0.5}$~\citep{intelligence2025pi_} & 3.0 & 26.0 & 34.0 & 92.0 & 59.0 & 36.0 & 31.0 & 40.1 \\
    \midrule
    \multirow{3}{*}{\makecell[l]{\textit{Tactile}\\\textit{VLA}}}
    & FTP-$\pi_{0.5}$~\citep{yuan2026ftp} & 4.0 & 47.0 & 72.0 & 77.0 & 26.0 & 30.0 & 19.0 & 39.3 \\
    & FTP-1~\citep{yuan2026ftp} & 3.0 & 64.0 & 79.0 & 97.0 & 65.0 & 48.0 & 47.0 & 57.6 \\
    & SimpleTouch~\citep{yang2026simpletouch} & 3.0 & 85.0 & \textbf{100.0} & \textbf{100.0} & 68.0 & 62.0 & 50.0 & 66.9 \\
    \midrule
    \rowcolor{toastfill}
    & PyRUA-Lean (Astra) + \sname{} & 75.0 & \textbf{100.0} & \textbf{100.0} & \textbf{100.0} & \textbf{100.0} & \textbf{100.0} & 60.0 & 90.7 \\
    \rowcolor{toastfill}
    & PyRUA-Lean (Fable) + \sname{} & \textbf{100.0} & \textbf{100.0} & \textbf{100.0} & \textbf{100.0} & \textbf{100.0} & \textbf{100.0} & \textbf{100.0} & \textbf{100.0} \\
    \rowcolor{toastfill}
    \multirow{-3}{*}{\makecell[l]{\textcolor{toastink}{\textit{\sname{}}}\\\textcolor{toastink}{\textit{(ours)}}}}
    & TacTalent (Astra) + \sname{} & 95.0 & \textbf{100.0} & \textbf{100.0} & 90.0 & 85.0 & 95.0 & \textbf{100.0} & 95.0 \\
    \bottomrule
    \end{tabular}
    \end{adjustbox}
  \end{subtable}
  \par\vspace{0.8em}
  \begin{subtable}{\textwidth}
    \centering
    \caption{OpenViTac}
    \label{tab:baseline_comparison_openvitac}
    \setlength{\tabcolsep}{2.0pt}
    \begin{adjustbox}{max width=\linewidth}
    \begin{tabular}{@{}llcccccccccc@{}}
    \toprule
    & Method & \makecell{Grasp\\fragile chip} & \makecell{Hardness\\classify} & \makecell{Insert\\USB} & \makecell{Insert\\block (v1)} & \makecell{Insert\\block (v2)} & \makecell{Pull\\drawer} & \makecell{Roughness\\classify} & \makecell{Roughness\\regrasp} & \makecell{Turn\\gear pair} & \makecell{\textit{Avg.}} \\
    \midrule
    \multirow{7}{*}{\textit{VLA}}
    & StarVLA (Qwen3)~\citep{community2026starvla} & 10.0 & 38.0 & 4.0 & 0.0 & 0.0 & 35.0 & 42.0 & 35.0 & 26.0 & 21.1 \\
    & StarVLA (Cosmos)~\citep{community2026starvla} & 1.0 & 67.0 & 3.0 & 1.0 & 3.3 & 22.0 & 94.0 & 9.0 & 33.0 & 25.9 \\
    & X-VLA~\citep{zheng2026x} & 42.0 & 30.0 & 2.0 & 3.0 & 0.7 & 76.0 & 56.0 & 47.0 & 84.0 & 37.9 \\
    & Xiaomi-Robotics~\citep{team2026xiaomi} & 24.0 & 46.0 & 5.0 & 2.0 & 0.0 & 84.0 & 54.0 & 62.0 & 73.0 & 38.9 \\
    & LingBot-VLA-2~\citep{wu2026foundation} & 41.0 & 58.0 & 8.0 & 5.0 & 2.7 & 92.0 & 58.0 & 53.0 & 78.0 & 44.0 \\
    & $\pi_{0.5}$ & 39.0 & 60.0 & 14.0 & 9.0 & 9.3 & 99.0 & 64.0 & 52.0 & 87.0 & 48.1 \\
    & InternVLA-A1.5~\citep{ma2026internvla} & 53.0 & 76.0 & 3.0 & 6.0 & 9.3 & 98.0 & 65.0 & 77.0 & 79.0 & 51.8 \\
    \midrule
    \multirow{2}{*}{\textit{WAM}}
    & LingBot-VA~\citep{li2026causal} & 22.0 & 44.0 & 2.0 & 2.0 & 6.0 & 15.0 & 39.0 & 40.0 & 59.0 & 25.4 \\
    & Fast-WAM~\citep{yuan2026fast} & 50.0 & 84.0 & 6.0 & 0.0 & 0.0 & 88.0 & 67.0 & 7.0 & 51.0 & 39.2 \\
    \midrule
    \multirow{2}{*}{\makecell[l]{\textit{Tactile}\\\textit{VLA}}}
    & FTP-1 & 60.0 & \textbf{100.0} & 27.0 & 12.0 & 8.3 & 94.0 & \textbf{100.0} & 78.0 & 83.0 & 62.5 \\
    & OpenVTLA~\citep{wu2026openvitac} & 69.0 & 99.0 & 27.0 & 11.0 & 8.0 & 99.0 & \textbf{100.0} & 90.0 & \textbf{91.0} & 66.0 \\
    \midrule
    \rowcolor{toastfill}
    & PyRUA-Lean (Astra) + \sname{} & 90.0 & 95.0 & 35.0 & 95.0 & 83.3 & \textbf{100.0} & 95.0 & \textbf{100.0} & 40.0 & 81.5 \\
    \rowcolor{toastfill}
    & PyRUA-Lean (Fable) + \sname{} & \textbf{100.0} & \textbf{100.0} & \textbf{92.9} & \textbf{100.0} & \textbf{100.0} & \textbf{100.0} & \textbf{100.0} & \textbf{100.0} & 50.0 & \textbf{93.7} \\
    \rowcolor{toastfill}
    \multirow{-3}{*}{\makecell[l]{\textcolor{toastink}{\textit{\sname{}}}\\\textcolor{toastink}{\textit{(ours)}}}}
    & TacTalent (Astra) + \sname{} & \textbf{100.0} & \textbf{100.0} & 85.0 & 65.0 & 66.7 & \textbf{100.0} & 95.0 & \textbf{100.0} & 70.0 & 86.9 \\
    \bottomrule
    \end{tabular}
    \end{adjustbox}
  \end{subtable}
\end{table*}
\clearpage
\section{Cost Analysis}
\label{sec:supp_cost}

\paragraph{Pricing.}
Costs are computed from token counts at list prices. GPT-6 Astra is priced at \$10, \$1, and \$50 per million uncached input, cached input, and output tokens, and Fable 5.2 at \$8, \$0.20, and \$40. Cache writes are priced at 1.25$\times$ the uncached input price for both models. The published records of TacTalent do not separate cache writes, so we price them as uncached input, which slightly underestimates the cost of these baseline episodes. Cost per success is the total cost divided by the number of successful episodes.

\paragraph{Raw tactile images are costly for the direct-action agent.}
\Cref{tab:supp_cost} reports the cost of each configuration. For TacTalent, raw tactile images increase the input tokens per VLM call by 27\% and the cost per episode by 19\% over the vision-only setting. \sname{} increases the input tokens per call by only 13\%, and its cost per episode stays 2\% below that of the vision-only setting.

\paragraph{Source of the savings.}
For TacTalent, the number of VLM calls is unchanged between the raw-tactile and \sname{} settings, and the savings come from shorter calls. For PyRUA-Lean, the agent makes 23\% fewer VLM calls with both VLMs, as the tactile state resolves contact events that the agent otherwise infers from camera images over several turns.

\newcommand{\dgood}[1]{\textcolor{deltagood}{#1}}
\newcommand{\dbad}[1]{\textcolor{deltabad}{#1}}

\begin{table*}[!htbp]
  \centering
  \small
  \caption{\textbf{Cost analysis.} Results are pooled over all episodes of UniVTAC and OpenViTac. Cost per success is the total cost divided by the number of successful episodes. Calls, tokens, and VLM time are means per episode, and $\Delta$ is the change from the raw-tactile setting to \sname{}, computed before rounding. PyRUA-Lean (Fable) uses the 246-episode subset. $^\dagger$Includes the published TacTalent records, with cost computed from their token counts. $^\ddagger$Over the 181 episodes per setting that we run ourselves.}
  \label{tab:supp_cost}
  \providecolor{deltagood}{HTML}{1D4ED8}
  \providecolor{deltabad}{HTML}{B91C1C}
  \providecommand{\dgood}[1]{\textcolor{deltagood}{#1}}
  \providecommand{\dbad}[1]{\textcolor{deltabad}{#1}}
  \setlength{\tabcolsep}{8.7pt}
  \begin{adjustbox}{max width=\linewidth}
  \begin{tabular}{@{}l r|rrrrrrr@{}}
    \toprule
    Framework (Model) & \makecell{Success\\(\%) $\uparrow$} & \makecell{Cost /\\episode (\$) $\downarrow$} & \makecell{Cost /\\success (\$) $\downarrow$} & \makecell{VLM\\calls $\downarrow$} & \makecell{Input /\\call (k) $\downarrow$} & \makecell{Input\\(k) $\downarrow$} & \makecell{Output\\(k) $\downarrow$} & \makecell{VLM\\time (s) $\downarrow$} \\
    \midrule
    PyRUA-Lean (Astra) & 56.1 & 0.622 & 1.108 & 14.9 & \textbf{10.5} & \textbf{156} & 6.2 & 253 \\
    \hspace{0.6em}+ raw tactile images & 73.6 & 0.666 & 0.904 & 16.9 & 11.1 & 187 & 6.2 & 260 \\
    \rowcolor{toastfill}
    \textcolor{toastink}{\hspace{0.6em}+ \sname{} (ours)} & \textbf{85.3} & \textbf{0.567} & \textbf{0.665} & \textbf{13.0} & 12.7 & 166 & \textbf{5.0} & \textbf{189} \\
    \textit{\hspace{0.6em}$\Delta$ vs.\ raw-tactile} & \dgood{$+$11.7} & \dgood{$-$15\%} & \dgood{$-$26\%} & \dgood{$-$23\%} & \dbad{$+$15\%} & \dgood{$-$11\%} & \dgood{$-$20\%} & \dgood{$-$27\%} \\
    \midrule
    PyRUA-Lean (Fable) & 58.1 & 2.419 & 4.162 & 14.3 & 36.0 & 513 & 45.1 & 590 \\
    \hspace{0.6em}+ raw tactile images & 78.9 & 1.884 & 2.389 & 14.8 & 30.4 & 448 & 34.3 & 465 \\
    \rowcolor{toastfill}
    \textcolor{toastink}{\hspace{0.6em}+ \sname{} (ours)} & \textbf{96.7} & \textbf{1.290} & \textbf{1.334} & \textbf{11.4} & \textbf{28.4} & \textbf{323} & \textbf{23.2} & \textbf{310} \\
    \textit{\hspace{0.6em}$\Delta$ vs.\ raw-tactile} & \dgood{$+$17.9} & \dgood{$-$31\%} & \dgood{$-$44\%} & \dgood{$-$23\%} & \dgood{$-$7\%} & \dgood{$-$28\%} & \dgood{$-$32\%} & \dgood{$-$33\%} \\
    \midrule
    TacTalent (Astra) & 74.7 & 2.088$^\dagger$ & 2.794$^\dagger$ & 19.4 & \textbf{33.9} & \textbf{656} & 11.2 & 396$^\ddagger$ \\
    \hspace{0.6em}+ raw tactile images & 86.4 & 2.489$^\dagger$ & 2.881$^\dagger$ & 19.4 & 43.0 & 832 & 11.0 & 358$^\ddagger$ \\
    \rowcolor{toastfill}
    \textcolor{toastink}{\hspace{0.6em}+ \sname{} (ours)} & \textbf{87.8} & \textbf{2.043} & \textbf{2.327} & \textbf{19.3} & 38.4 & 743 & \textbf{9.7} & \textbf{309}$^\ddagger$ \\
    \textit{\hspace{0.6em}$\Delta$ vs.\ raw-tactile} & \dgood{$+$1.4} & \dgood{$-$18\%} & \dgood{$-$19\%} & $\pm$0\% & \dgood{$-$11\%} & \dgood{$-$11\%} & \dgood{$-$12\%} & \dgood{$-$14\%} \\
    \bottomrule
  \end{tabular}
  \end{adjustbox}
\end{table*}

\clearpage
\section{Tactile State Usage Analysis}
\label{sec:supp_interpreter_analysis}

\begin{figure*}[!htbp]
  \centering
  \includegraphics[width=1.0\linewidth]{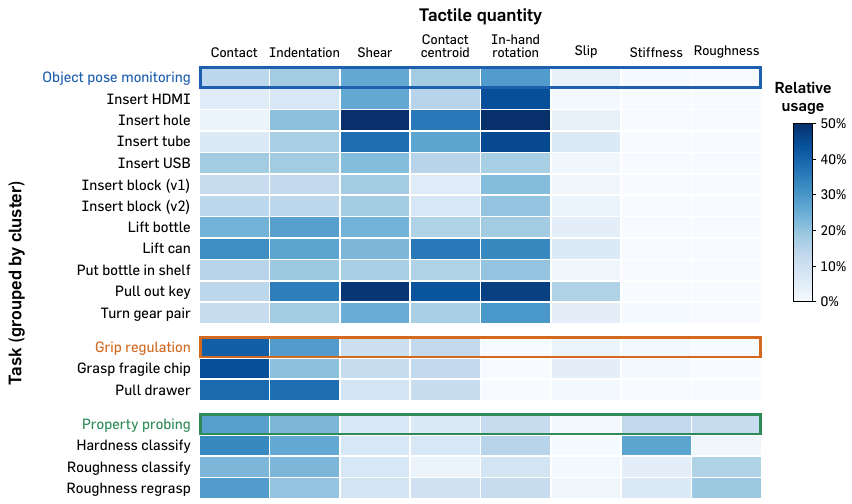}
  \caption{\textbf{Task-dependent usage of the tactile state.}
  Each row shows the usage distribution over the eight tactile quantities, normalized to sum to one.
  Tasks are grouped by cluster, with outlined rows showing the pooled usage of each cluster.}
  \label{fig:supp_usage_profiles}
\vspace{-0.7\baselineskip}
\end{figure*}

\paragraph{Usage measurement.}
We analyze 7{,}473 code cells from all 606 episodes of PyRUA-Lean with \sname{}. For each task, we pool the code cells from both VLMs and measure the percentage of cells that reference each tactile value (\cref{fig:supp_usage_profiles}).

\paragraph{Task clustering.}
We normalize these percentages to sum to one for each task. We then group the 16 tasks using agglomerative clustering with average linkage and the Jensen--Shannon distance~\citep{lin1991divergence, endres2003new}. This distance is symmetric and remains well-defined when some tactile quantities are never used. The silhouette score~\citep{rousseeuw1987silhouettes} selects three clusters.

\paragraph{Cluster-wise usage patterns.}
In-hand rotation and shear are the most frequently referenced quantities in the \emph{object pose monitoring} cluster, while contact and indentation are the most frequently referenced in the \emph{grip regulation} cluster. Stiffness and roughness take a larger share of usage in the \emph{property probing} cluster than in the other clusters. These patterns show that the agent selects tactile quantities according to the physical demands of each task.

\paragraph{Single-value ablation.}
For the ablation in \cref{sec:exp_ablation}, we select from each cluster one task on which \sname{} clearly improves over both baseline settings. In each single-value setting, we keep only one tactile quantity in the tactile state. All settings use the same 20 episodes per task as the full \sname{}.

The agent's behavior helps explain the results in \cref{tab:single_value}. On \texttt{grasp\_fragile\_chip}, the agent uses whichever value it receives as a contact indicator, achieving 70\% to 85\% success. On \texttt{hardness\_classify}, indentation is frequently used in the full-state setting (\cref{fig:supp_usage_profiles}), and both indentation and stiffness alone achieve 100\% success. The rotation-only setting reveals a less direct strategy. A soft block sits unstably in the grasp, and the agent infers softness from variations in its estimated in-hand orientation. This indirect strategy achieves 95\% success at \$0.44 per episode, whereas the full state achieves the same success rate at \$0.30 with a direct estimate of stiffness available.
\clearpage
\section{Details of Unseen Objects}
\label{sec:supp_unseen}

\paragraph{Objects.}
\begin{wrapfigure}{r}{0.48\linewidth}
\vspace{-0.7\baselineskip}
  \centering
  \includegraphics[width=\linewidth]{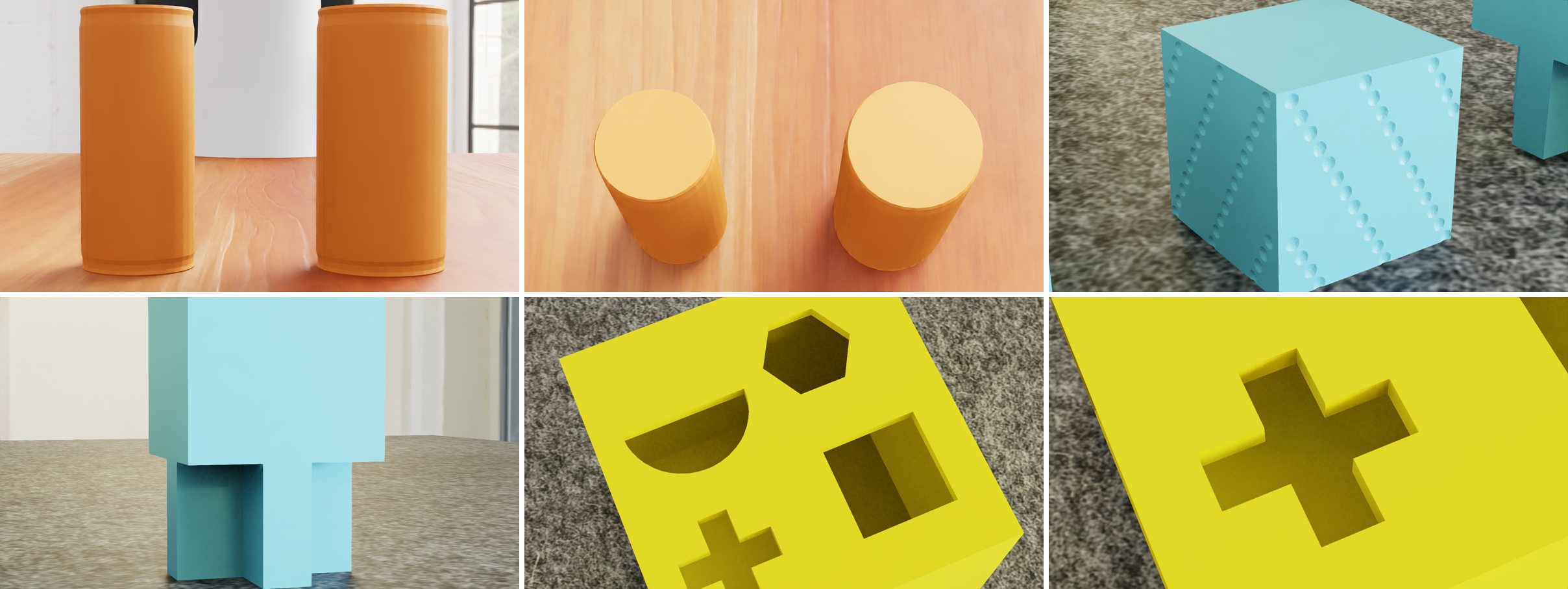}
  \caption{\textbf{Unseen objects in their task scenes.} The top row shows the unseen 35\,mm can (left in each view) beside the 40\,mm can from the front (left) and from above (middle), followed by the dimpled block (right). The bottom row shows the cross-peg block (left) and the target box with the added cross-shaped hole (middle, right).}
  \label{fig:supp_unseen_objects}
\vspace{-0.7\baselineskip}
\end{wrapfigure}
\Cref{fig:supp_unseen_objects} shows the three unseen objects. Each introduces a variation in size, texture, or geometry. The 35\,mm can is smaller than the 40, 50, and 60\,mm cans used in \texttt{lift\_can}~\citep{chen2026univtac}, resulting in a more curved contact surface.
The dimpled block has the same size as the original block of \texttt{insert\_block\_v1}, but its surface carries small pits, which changes its imprint on the gel. 
The cross-peg block extends the original block with a cross-shaped peg, and we also modify the task so that it only succeeds when the peg is inserted into a matching cross-shaped hole. Since this insertion differs from the original task, we provide a corresponding task description and tip.

\paragraph{Setup.}
All experiments use PyRUA-Lean with GPT-6 Astra on the same evaluation seeds and with the same run settings as in the main evaluation.
We use the tactile interpreter without retraining any of its heads. For the rotation head, the agent names each unseen object as its original counterpart.

\paragraph{Results.}
\Cref{tab:supp_unseen} reports the results together with those of the original objects. \sname{} retains most of its success on the 35\,mm can and the dimpled block, succeeding in 19 and 17 of 20 episodes compared with 20 and 19 on the original objects. On the cross-peg block, \sname{} succeeds in 13 episodes. The vision-only agent also drops from 8 to 4 successes on this object, which indicates that the harder insertion, rather than the interpreter, accounts for most of the drop. The 35\,mm can and the dimpled block cost about as much per episode as the original objects. The cross-peg block costs about 60\% more than the original block with \sname{}, mainly because more of its episodes fail and a failed episode runs until the command budget is spent. On \texttt{lift\_can}, \sname{} costs more per episode than vision only. This is because the vision-only agent ends its episodes after fewer than three VLM calls on average, yet fails in 18 of 20 episodes on the original cans and in every episode on the 35\,mm can. Per successful episode, \sname{} is cheaper than vision only on every object with a vision-only success.

\begin{table}[!htbp]
  \centering
  \small
  \caption{\textbf{Results on the unseen objects and on the original objects of their tasks.} PyRUA-Lean with GPT-6 Astra \textit{xhigh} over the same 20 episodes per row. Each object row is vision only, and the shaded row below it adds \sname{}. Cost per success is the total cost divided by the number of successful episodes, and -- marks a setting without any successful episode.}
  \label{tab:supp_unseen}
  \setlength{\tabcolsep}{6pt}
  \begin{tabular}{@{}lc|cccc@{}}
    \toprule
    Object (setting) & \makecell{Success\\rate (\%) $\uparrow$} & \makecell{VLM\\calls $\downarrow$} & \makecell{VLM\\time (s) $\downarrow$} & \makecell{Cost /\\episode (\$) $\downarrow$} & \makecell{Cost /\\success (\$) $\downarrow$} \\
    \midrule
    \multicolumn{2}{@{}l|}{\texttt{lift\_can}} & & & & \\
    Original cans & 10 & 2.9 & 29 & 0.07 & 0.70 \\
    \rowcolor{toastfill}
    \textcolor{toastink}{\hspace{0.6em}+ \sname{} (ours)} & \textbf{100} & 9.3 & 83 & 0.33 & 0.33 \\
    35\,mm can & 0 & 2.1 & 14 & 0.05 & -- \\
    \rowcolor{toastfill}
    \textcolor{toastink}{\hspace{0.6em}+ \sname{} (ours)} & \textbf{95} & 8.7 & 79 & 0.31 & 0.33 \\
    \midrule
    \multicolumn{2}{@{}l|}{\texttt{insert\_block\_v1}} & & & & \\
    Original block & 40 & 13.6 & 222 & 0.59 & 1.48 \\
    \rowcolor{toastfill}
    \textcolor{toastink}{\hspace{0.6em}+ \sname{} (ours)} & \textbf{95} & 11.6 & 154 & 0.47 & 0.49 \\
    Dimpled block & 50 & 14.3 & 234 & 0.61 & 1.22 \\
    \rowcolor{toastfill}
    \textcolor{toastink}{\hspace{0.6em}+ \sname{} (ours)} & \textbf{85} & 11.5 & 153 & 0.48 & 0.56 \\
    Cross-peg block & 20 & 15.4 & 241 & 0.64 & 3.20 \\
    \rowcolor{toastfill}
    \textcolor{toastink}{\hspace{0.6em}+ \sname{} (ours)} & \textbf{65} & 16.7 & 206 & 0.75 & 1.15 \\
    \bottomrule
  \end{tabular}
\end{table}
\clearpage
\section{Details of Reactive Tasks}
\label{sec:supp_reactive}

We provide details on \texttt{Penetrate Box} (Supp.~\ref{sec:supp_penetrate_box}) and \texttt{Occluded Handover} (Supp.~\ref{sec:supp_occluded_handover}). In both tasks, the simulation continues running while the VLM is queried. The robot holds its last pose, but any object in contact with the stick it holds continues to interact.

\subsection{Penetrate Box}
\label{sec:supp_penetrate_box}

\paragraph{Task.}
The same Franka Panda arm from our main evaluation holds a 35\,cm stick of $10 \times 10$\,mm cross-section by one end, pointing forward and about $20^\circ$ downward. The closed box has a $34 \times 8$\,cm slot in its front panel and a slot of the same size 7.8\,cm lower in its back panel. Three bottles stand inside the box, one on the straight path to the back slot and one on each side of it, and their positions are randomized for each seed. The agent sees the scene only through a single camera outside the box. Motions run at 60 commands per simulated second, with a budget of 1{,}500 motion commands.

\paragraph{Success and failure.}
An episode succeeds when the stick passes through the back slot. It fails when a bottle tilts by more than $10^\circ$ or moves by more than 20\,mm, or when the stick leaves the grasp.

\paragraph{Prompt and interpreter.}
All three settings receive the same task description, which states that the simulation continues running, and the following tip.
\begin{quote}
\small\itshape
Push along the stick's own axis in short steps and stop as soon as the tip meets something; back the stick fully out before moving it sideways to try another line. A bump turns the stick in your grip, so check its direction and restore it before the next push.
\end{quote}
With \sname{}, the agent additionally receives the scale of the shear change that a contact at the tip causes.
\begin{quote}
\small\itshape
A contact at the tip usually shows as a change of 0.03--0.07 mm in the shear along the stick (\texttt{shear\_eef[2]}) on both pads over 6 mm of push, in either direction; while the stick moves freely that change stays below 0.01 mm. Smaller steps give proportionally smaller changes per command.
\end{quote}
Contact at the other end of the long stick produces a much weaker tactile signal than the contacts of the benchmark tasks. We therefore retrain the per-pad and rotation heads using additional playground data. 

\paragraph{Results.}
Of the 20 vision-only and raw-tactile failures, 17 are a bottle tilted past $10^\circ$, and 3 are a bottle moved past 20\,mm. \sname{} solves all six seeds that both baselines fail. In 12 of its 19 successful episodes, every bottle stays below $0.4^\circ$ of tilt, and in the remaining 7, the agent stops before the bottle reaches the limit. \Cref{tab:supp_live_eff} extends \cref{tab:live}. With \sname{}, the agent writes fewer and longer cells that loop over \texttt{robo.touch()}, so each of its VLM calls takes about twice as long, but it issues 3.0$\times$ fewer calls than the raw-tactile setting and lowers the cost per success from \$1.11 to \$0.50.

\begin{table}[!htbp]
  \centering
  \small
  \caption{\textbf{Efficiency on \texttt{Penetrate Box}.} PyRUA-Lean with GPT-6 Astra \emph{xhigh}, means over the 20 episodes of each setting. Cost per success is the total cost divided by the number of successful episodes.}
  \label{tab:supp_live_eff}
  \setlength{\tabcolsep}{6pt}
  \begin{tabular}{@{}lccccc@{}}
    \toprule
    Framework (Model) & \makecell{VLM\\calls $\downarrow$} & \makecell{VLM\\time (s) $\downarrow$} & \makecell{Input\\tokens (k) $\downarrow$} & \makecell{Cost /\\episode (\$) $\downarrow$} & \makecell{Cost /\\success (\$) $\downarrow$} \\
    \midrule
    PyRUA-Lean (Astra) & 17.9 & 161 & 169 & 0.50 & 1.24 \\
    \hspace{0.6em}+ raw tactile images & 25.5 & 206 & 283 & 0.66 & 1.11 \\
    \rowcolor{toastfill}
    \textcolor{toastink}{\hspace{0.6em}+ \sname{} (ours)} & \textbf{8.4} & \textbf{148} & \textbf{86} & \textbf{0.47} & \textbf{0.50} \\
    \bottomrule
  \end{tabular}
\end{table}

\clearpage

\paragraph{Qualitative examples.}
\Cref{fig:supp_pb_success,fig:supp_pb_failure} show one successful episode with \sname{} and one failed episode with vision only on \texttt{Penetrate Box}. With \sname{}, the agent pushes the stick into the box with a \texttt{move\_delta()} guarded by an \texttt{until} condition, and the motion stops as soon as the stick nudges a bottle hidden from the camera. The bottle tilts by at most 7.3$^\circ$ and settles upright. The agent then backs the stick out, re-enters on a path that clears the bottles, and passes the stick through the back slot. With vision only, the agent pushes along a single straight line and tips a hidden bottle past 10$^\circ$.       

\begin{figure}[!htbp]
  \centering
  \includegraphics[width=\linewidth]{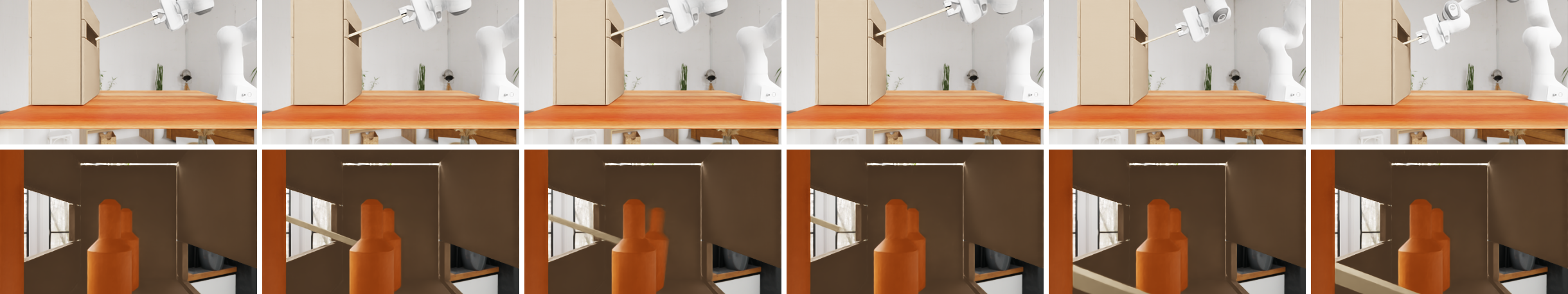}
  \caption{\textbf{Success on \texttt{Penetrate Box} with \sname{}.} From left to right, the stick enters the box, its tip meets a bottle the camera cannot see and the guarded push stops, the agent backs out, re-enters on a shifted path, and threads the stick through the back slot. \textbf{Top:} the camera view given to the agent. \textbf{Bottom:} a camera inside the box, shown for illustration only and never given to the agent.}
  \label{fig:supp_pb_success}
\end{figure}

\begin{figure}[!htbp]
  \centering
  \includegraphics[width=\linewidth]{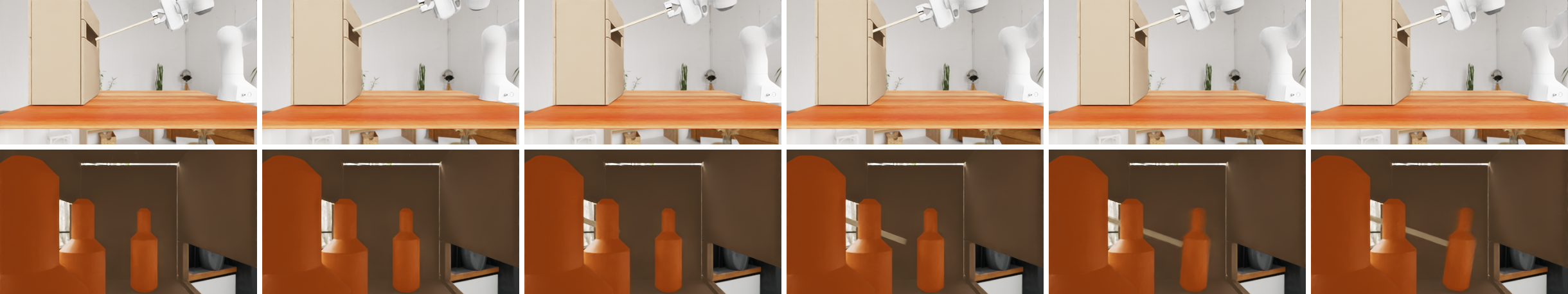}
  \caption{\textbf{Failure on \texttt{Penetrate Box} with vision only.} From left to right, the agent aims at the slot, pushes the stick in along one straight line, passes the nearest bottle, and hits a hidden bottle, which tips past 10$^\circ$ and ends the episode. The agent's view barely changes throughout, since nothing outside the box shows the collision. \textbf{Top:} the camera view given to the agent. \textbf{Bottom:} a camera inside the box, shown for illustration only and never given to the agent.}
  \label{fig:supp_pb_failure}
\end{figure}

\clearpage

\subsection{Occluded Handover}
\label{sec:supp_occluded_handover}

\paragraph{Task.}
The robot holds the same stick from \texttt{Penetrate Box} by one end and must pass it through a 55\,mm round hole in a wall, then release it once a scripted partner arm behind the wall grabs the other end of the stick. The agent sees the scene only through a single camera behind the robot, from which the wall hides the partner except for its upper arm. The hole position is randomized for each seed and is not given to the agent. Motions run at 60 commands per simulated second, with a budget of 1{,}500 motion commands.

\paragraph{Partner.}
Once the stick has passed at least 8\,cm through the hole for 0.3\,s, the partner waits a random 1 to 4\,s, grabs the other end of the stick, holds for a random 0.1 to 0.3\,s, and then pulls the stick along its axis. The random delays prevent the agent from timing the release in advance.

\paragraph{Success and failure.}
An episode succeeds when the robot releases the stick after the partner grabs it and the partner still holds the stick 0.5\,s after the release. It fails when the robot releases the stick before the partner grabs it, resists the pull beyond 20\,N, or lets the stick slide more than 10\,mm through its gripper, or when the stick leaves the grasp before the release.

\paragraph{Prompt and interpreter.}
All three settings receive the same task description, which states that the simulation continues running, and the following tip.
\begin{quote}
Find the hole, push the stick's free end through it, then keep the arm still.
\end{quote}
The tip does not say when to release, and the agent with \sname{} receives no scale of the tactile signal. We reuse the heads retrained for \texttt{Penetrate Box} without further training.

\paragraph{Results.}
With raw tactile images, the force already exceeds 20\,N by the time the agent sees the returned tactile images in 15 of its 20 failures. The vision-only agent releases when it sees the partner's arm, partially visible above the wall, move down toward the stick, and succeeds in 9 episodes. In all three settings the agent threads the stick through the hole in at least 19 episodes, so the performance gap comes mainly from the release. With \sname{}, the agent writes a cell in every episode that loops over \texttt{robo.touch()} and opens the gripper once the shear along the stick exceeds a chosen threshold. In its 17 successful episodes, it releases 233 to 308\,ms after the pull starts. \Cref{tab:handover} extends \cref{tab:live}. The agent with \sname{} issues 2.4$\times$ fewer VLM calls than the raw-tactile setting and lowers the cost per success from \$1.92 with vision only to \$0.55.

\begin{table}[!htbp]
  \centering
  \small
  \caption{\textbf{Efficiency on \texttt{Occluded Handover}.} PyRUA-Lean with GPT-6 Astra \emph{xhigh}, means over the 20 episodes of each setting. Cost per success is the total cost divided by the number of successful episodes, and -- marks a setting without any successful episode.}
  \label{tab:handover}
  \setlength{\tabcolsep}{6pt}
  \begin{tabular}{@{}lccccc@{}}
    \toprule
    Framework (Model) & \makecell{VLM\\calls $\downarrow$} & \makecell{VLM\\time (s) $\downarrow$} & \makecell{Input\\tokens (k) $\downarrow$} & \makecell{Cost /\\episode (\$) $\downarrow$} & \makecell{Cost /\\success (\$) $\downarrow$} \\
    \midrule
    PyRUA-Lean (Astra) & 19.6 & 212 & 299 & 0.86 & 1.92 \\
    \hspace{0.6em}+ raw tactile images & 20.6 & 175 & 318 & 0.84 & -- \\
    \rowcolor{toastfill}
    \textcolor{toastink}{\hspace{0.6em}+ \sname{} (ours)} & \textbf{8.6} & \textbf{112} & \textbf{97} & \textbf{0.47} & \textbf{0.55} \\
    \bottomrule
  \end{tabular}
\end{table}

\clearpage

\paragraph{Qualitative examples.}
\Cref{fig:supp_handover_success,fig:supp_handover_failure} show one successful episode with \sname{} and one failed episode with vision only on \texttt{Occluded Handover}. With \sname{}, the first push meets the wall beside the hole, and the guarded motion stops it. The agent backs off, re-aims from the camera, and threads the stick through the hole. From then on, the robot's forearm hides the hole and the partner's hand from the camera. The agent releases the stick 267\,ms after the pull starts, at a pull force of 14.1\,N, well below the 20\,N limit. With vision only, the agent threads the stick and releases it when it sees the partner's arm come down. However, the gripper opens before the partner has grabbed the stick, so the episode fails.

\begin{figure}[!htbp]
  \centering
  \includegraphics[width=\linewidth]{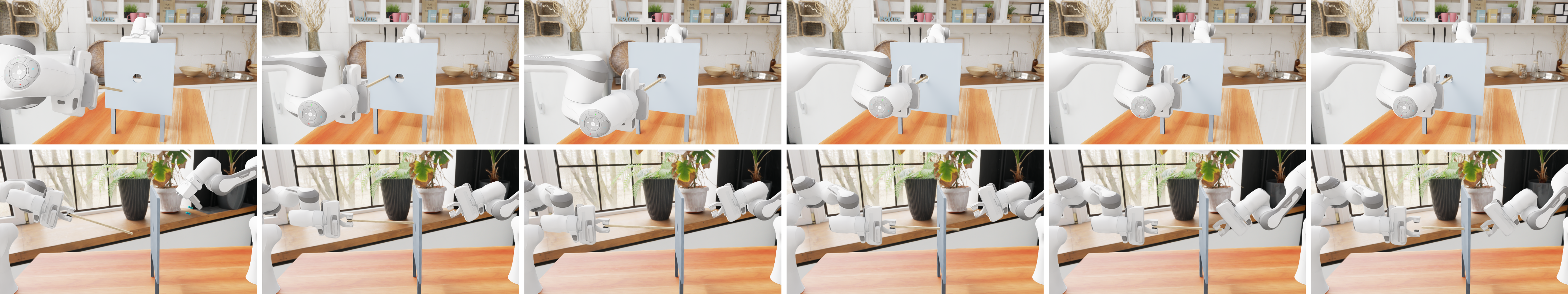}
  \caption{\textbf{Success on \texttt{Occluded Handover} with \sname{}.} From left to right, the first push meets the wall beside the hole and the guarded push stops, the agent backs off and re-aims, threads the stick through the hole, holds it while the partner grabs it, and releases it 267\,ms after the pull starts. \textbf{Top:} the camera view given to the agent. \textbf{Bottom:} a side camera, shown for illustration only and never given to the agent.}
  \label{fig:supp_handover_success}
\end{figure}

\begin{figure}[!htbp]
  \centering
  \includegraphics[width=\linewidth]{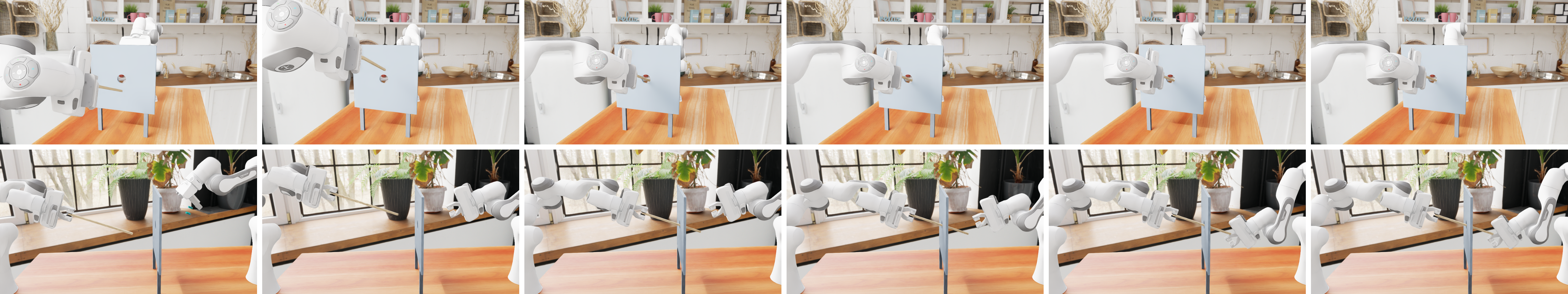}
  \caption{\textbf{Failure on \texttt{Occluded Handover} with vision only.} From left to right, the agent aims at the hole and threads the stick. It then sees the partner's arm come down and opens the gripper before the partner has grabbed the stick, which ends the episode. \textbf{Top:} the camera view given to the agent. \textbf{Bottom:} a side camera, shown for illustration only and never given to the agent.}
  \label{fig:supp_handover_failure}
\end{figure}}

\end{document}